\pdfoutput=1
\documentclass[a4paper,fleqn]{cas-sc}
\usepackage[american]{babel}
\usepackage[backend=biber,style=apa]{biblatex}
\usepackage{xpatch}
\DeclareFieldFormat[article]{eid}{Article\addspace #1}
\xpatchbibdriver{article}{\printfield{pages}}
  {\iffieldundef{eid}{\printfield{pages}}{\printfield{eid}}}{}{}
\DeclareFieldFormat{apabookvolume}{Vol\adddot\space #1}
\xpatchbibmacro{addinfo1}{\ifentrytype{inbook}{\printfield{pages}}{}}
  {\ifentrytype{inbook}{\printfield[apabookvolume]{volume}%
    \setunit*{\addcomma\space}\printfield{pages}}{}}{}{}
\usepackage{microtype}

\usepackage{amsmath,amssymb}
\usepackage{graphicx}
\usepackage{booktabs}
\usepackage{multirow}

\usepackage[nameinlink,noabbrev]{cleveref}
\crefname{section}{section}{sections}
\crefname{equation}{equation}{equations}
\crefname{figure}{figure}{figures}
\crefname{table}{table}{tables}

\begin{document}
\shorttitle{AgentEOS-Bench}
\shortauthors{Y. Yan et~al.}

\title[mode=title]{AgentEOS-Bench: Benchmarking LLM Agents for Multi-Satellite Earth Observation Scheduling}

\author[1,2]{Yu Yan}
\ead{yany226@mail2.sysu.edu.cn}
\author[3]{Ran Sun}
\ead{sunr1990@163.com}
\author[4]{Chengxi Zhang}
\ead{dongfangxy@163.com}
\author[1,2]{Jihe Wang}
\cormark[1]
\ead{wangjihe@mail.sysu.edu.cn}

\affiliation[1]{organization={School of Aeronautics and Astronautics, Sun Yat-sen University},
    city={Shenzhen}, postcode={518107}, country={China}}
\affiliation[2]{organization={School of Aeronautics and Astronautics, Shenzhen Campus of Sun Yat-sen University},
    city={Shenzhen}, postcode={518107}, country={China}}
\affiliation[3]{organization={School of Optical-Electrical and Computer Engineering, University of Shanghai for Science and Technology},
    city={Shanghai}, postcode={200093}, country={China}}
\affiliation[4]{organization={School of Internet of Things Engineering, Jiangnan University},
    city={Wuxi}, postcode={214122}, country={China}}
\cortext[cor1]{Corresponding author.}

\begin{abstract}
    The multi-satellite Earth observation scheduling problem (MSEOSP) requires maximizing observation reward under coupled time-window, attitude slewing, and dynamic resource constraints. However, traditional solvers need manual tuning, while direct prompting, function-level evolution, and preset pipelines limit how large language models (LLMs) design solvers. To address these issues, we introduce AgentEOS-Bench, a benchmark for evaluating LLM agents on multi-satellite scheduling. AgentEOS-Bench provides a realistic scheduling model and multi-scale datasets with synthetic instances. Its evaluator returns detailed feedback, including objective scores, specific constraint violations, runtimes, and error messages. For fair comparison, the benchmark supports two modes: function-level generation and solver-level development from scratch. Using AgentEOS-Bench, we evaluate metaheuristics, deep reinforcement learning (DRL), evolutionary frameworks, and LLM agents. Without external optimization libraries, LLM agents build complete solvers from scratch using one to four formal evaluations. These solvers adapt to problem scale by combining greedy construction, dynamic programming, and local search. Our best agent achieves the highest mean reward across all six scales on development and unseen instances. Its frozen solvers also transfer well to larger scales without extra development. Compared with evolutionary baselines, it cuts formal evaluations by over tenfold and averages 0.54 hours per scale. Our code is available at \url{https://github.com/YYan99/AgentEOS-Bench}.
\end{abstract}

\maketitle

\section{Introduction}
\label{sec:introduction}

Earth observation satellite (EOS) constellations play a central role in disaster response, environmental monitoring, and land mapping~\parencite{survey}. As constellations expand and user requests multiply, multi-satellite Earth observation scheduling problem (MSEOSP) has become a primary bottleneck in satellite operations~\parencite{survey,kim}. Within a planning horizon, a scheduler must select observation tasks across multiple satellites and assign exact start times within candidate visibility windows. In agile satellite missions, these discrete and continuous decisions are tightly coupled~\parencite{agilesurvey,relax}. Transition times between consecutive observations on the same satellite depend on attitude slewing angles~\parencite{alns}. Imaging away from the preferred window interval lowers image quality and task reward~\parencite{profit,quality}. Meanwhile, onboard energy and storage levels vary with observations, solar recharging, and ground station downlinks~\parencite{cp}. Computing high-quality, feasible schedules under strict operational time limits therefore remains a difficult optimization problem.

Researchers have tackled MSEOSP using operations research (OR), reinforcement learning (RL), and more recently, large language models (LLMs). Exact methods such as mixed-integer linear programming (MILP) and constraint programming, including the CP-SAT solver based on satisfiability techniques, provide optimality bounds~\parencite{kim,cp}. However, they struggle to scale to dense conflicts and large task sets under tight runtime budgets~\parencite{cp}. Metaheuristics like genetic algorithms (GA)~\parencite{ga,chromosome} and adaptive large neighborhood search (ALNS)~\parencite{alns} scale better, but rely on hand-crafted operators. Deep reinforcement learning (DRL) methods such as proximal policy optimization (PPO) avoid manual search rules, yet require training and careful reward shaping~\parencite{ppo,satppo,comparerl}. To reduce manual engineering, recent studies have applied LLMs at increasing levels of autonomy. Early efforts prompt LLMs to output mission schedules directly~\parencite{kim}, build optimization models~\parencite{construct}, or coordinate staged scheduling~\parencite{tristage}. Direct schedule generation, however, must encode mission constraints in prompts and can exceed context limits on large instances~\parencite{kim}. Other studies use LLMs to evolve reusable heuristics automatically~\parencite{fun,eoh,ye2024reevo,llm4ad_survey}, including satellite scheduling rules~\parencite{bom,dispatch} and ALNS destroy operators~\parencite{evalns}. Still, function-level evolution fixes the outer algorithm skeleton and only rewrites a local scoring rule. Multi-agent frameworks such as AgentAD~\parencite{agentad} broaden code generation, yet still rely on preset roles and fixed debugging pipelines.

Tool-augmented LLM agents offer a more flexible alternative by operating directly inside an executable workspace~\parencite{swe}. In this open-workspace setting, termed AgentEOS, a single agent plans its own analysis, coding, local testing, and debugging steps. Rather than filling a fixed template, the agent builds and refines a complete scheduling solver from scratch. This autonomy expands the algorithmic search space, yet it also complicates fair and reproducible evaluation. In practice, solver quality depends not only on the base LLM, but also on workspace permissions, feedback detail, and the agent harness~\parencite{swe}. Development efficiency also matters, as formal evaluator queries, wall-clock time, and token usage vary widely across methods. Moreover, autonomous agents can overfit small development sets or exploit coincidental problem structure through fragile shortcuts. Standardized pre-deployment evaluation is therefore needed to compare agent-built solvers fairly against classical and evolutionary methods.

Existing benchmarks leave a clear gap in evaluating autonomous solver development for satellite scheduling. Domain testbeds such as EOSpython~\parencite{eospython}, AEOS-Bench~\parencite{aeosbench}, and EOS-Bench~\parencite{eosbench} assess scheduling solutions across realistic orbital scenarios. Because they score final schedules rather than solver synthesis, they do not capture development cost or search-space effects. Conversely, agent benchmarks such as ALE-Bench~\parencite{alebench}, AlgoTune~\parencite{algotune}, HeuriGym~\parencite{heurigym}, and CO-Bench~\parencite{cobench} evaluate agent-written algorithms and numerical programs. However, they do not couple continuous observation windows, attitude slewing transitions, and onboard satellite resource budgets. They also do not compare function-level evolution and open-workspace LLM agents under identical instances and runtime limits.

To bridge this gap, this study introduces AgentEOS-Bench, a unified benchmark for evaluating autonomous solver development in MSEOSP. Table~\ref{tab:related-benchmarks} contrasts AgentEOS-Bench with existing benchmarks across domain, coupled EOS constraints, search space, and evaluated methods. Under identical instances and runtime budgets, AgentEOS-Bench compares exact solvers, metaheuristics, DRL policies, evolutionary LLM frameworks, and LLM agents. Beyond comparing schedule quality, it evaluates development cost, solver structure, out-of-distribution generalization, and practical failure modes. The main contributions of this work are summarized as follows:

\begin{enumerate}
    \renewcommand{\labelenumi}{\arabic{enumi})}
    \item We build AgentEOS-Bench, a benchmark for agentic satellite scheduling, to evaluate LLM agents against classic, reinforcement learning, and evolutionary baselines. It combines coupled orbital constraints, configurable instance generation, dual search modes, and detailed diagnostic feedback in one controlled environment.

    \item We provide empirical insights across six scales: our best agent achieves the highest mean reward while cutting formal evaluations by over tenfold. Ablations show that solver-level freedom improves unseen generalization, while local self-testing reduces formal evaluator queries by more than half.

    \item We analyze generated solvers to show how agents switch from dynamic programming on small scales to local search on large scales. We also evaluate unseen-instance generalization, zero-timeout cross-scale transfer, and robustness under decoupled resource constraints.
\end{enumerate}

The remainder of this paper is organized as follows. Section~\ref{sec:related-work} reviews related work on multi-satellite scheduling, LLM-driven algorithm design, and optimization benchmarks. Section~\ref{sec:problem} formulates the MSEOSP model and its operational constraints. Section~\ref{sec:protocol} defines the AgentEOS workflow and examines the challenges of evaluating agentic solver development. Section~\ref{sec:dataset} details AgentEOS-Bench, covering its instance generator, search modes, feedback design, metrics, and visualization interface. Section~\ref{sec:experiments} presents the experimental setup, main performance and cost comparisons, mechanism ablations, solver analyses, and generalization tests. Section~\ref{sec:discussion} discusses key empirical findings and practical trade-offs. Finally, Section~\ref{sec:conclusion} concludes the paper and outlines future research directions.

\begin{table}[htbp]
    \centering
    \caption{Comparison of AgentEOS-Bench with existing satellite scheduling and agentic optimization benchmarks. In Search Space, ``--'' denotes schedule-level evaluation without automated code generation. OR denotes exact solvers, constructive heuristics, and metaheuristics; RL denotes reinforcement learning; Agent denotes iterative LLM agents.}
    \label{tab:related-benchmarks}
    \small
    \setlength{\tabcolsep}{3pt}
    \renewcommand{\arraystretch}{1.12}
    \begin{tabular*}{\linewidth}{@{}l@{\extracolsep{\fill}}lcll@{}}
        \toprule
        \textbf{Benchmark} & \textbf{Domain} & \textbf{EOS Coupling} & \textbf{Search Space} & \textbf{Evaluated Methods} \\
        \midrule
        \multicolumn{5}{@{}l}{\textit{Satellite scheduling}} \\
        \addlinespace[2pt]
        \begin{tabular}[c]{@{}l@{}}EOSpython\\\parencite{eospython}\end{tabular} & Agile EOS & $\checkmark$ & -- & OR \\
        \addlinespace[2pt]
        \begin{tabular}[c]{@{}l@{}}AEOS-Bench\\\parencite{aeosbench}\end{tabular} & Multi-satellite EOS & $\checkmark$ & -- & OR, RL \\
        \addlinespace[2pt]
        \begin{tabular}[c]{@{}l@{}}EOS-Bench\\\parencite{eosbench}\end{tabular} & Multi-satellite EOS & $\checkmark$ & -- & OR, RL \\
        \midrule
        \multicolumn{5}{@{}l}{\textit{Agentic optimization}} \\
        \addlinespace[2pt]
        \begin{tabular}[c]{@{}l@{}}ALE-Bench\\\parencite{alebench}\end{tabular} & Algorithm engineering & -- & Full solver & Agent \\
        \addlinespace[2pt]
        \begin{tabular}[c]{@{}l@{}}AlgoTune\\\parencite{algotune}\end{tabular} & Numerical programs & -- & Speed-up function & Agent \\
        \addlinespace[2pt]
        \begin{tabular}[c]{@{}l@{}}HeuriGym\\\parencite{heurigym}\end{tabular} & \begin{tabular}[c]{@{}l@{}}Combinatorial\\optimization\end{tabular} & -- & Full heuristic & Agent \\
        \addlinespace[2pt]
        \begin{tabular}[c]{@{}l@{}}CO-Bench\\\parencite{cobench}\end{tabular} & \begin{tabular}[c]{@{}l@{}}Combinatorial\\optimization\end{tabular} & -- & \texttt{solve} template & LLM evolution, Agent \\
        \midrule
        \textbf{AgentEOS-Bench (Ours)} & Multi-satellite EOS & $\checkmark$ & \begin{tabular}[c]{@{}l@{}}Function and\\full solver\end{tabular} & \begin{tabular}[c]{@{}l@{}}OR, RL,\\LLM evolution, Agent\end{tabular} \\
        \bottomrule
    \end{tabular*}
\end{table}

\section{Related Work}
\label{sec:related-work}

\subsection{Modeling and algorithmic paradigms for MSEOSP}

Research on MSEOSP spans problem formulation, exact optimization, heuristic search, and learning-based policies~\parencite{survey,agilesurvey}. Agile satellites turn imaging into an orienteering problem with time-dependent rewards and maneuver-dependent transitions~\parencite{alns,profit}. To handle large heterogeneous requests, \textcite{heterogeneousEOS} build candidate imaging strips and select them by marginal benefit. On the exact side, \textcite{cp} combine constraint programming with local search to tighten solutions under onboard resource limits. \textcite{relax} instead apply Lagrangian relaxation to decompose time-dependent coupling across multiple agile satellites.

Metaheuristics remain the main choice for large constellations because they trade optimality proofs for runtime flexibility. GAs improve search efficiency via integer reconfiguration~\parencite{ga} or matrix-driven preprocessing and chromosome polymorphism~\parencite{chromosome}. Other evolutionary studies use differential evolution ensembles~\parencite{deemEOS} or hybrid multi-objective strategies for area targets~\parencite{areaNSGA}. Neighborhood methods such as ALNS use multiple destroy and regret-insertion operators under time-dependent transitions~\parencite{alns}. Learning methods instead formulate window selection as a Markov decision process~\parencite{satmdp} and compare RL policies~\parencite{comparerl}. Recent policies target multi-task fairness with PPO~\parencite{satppo} or image quality via multi-objective neural networks~\parencite{quality}. Across these paradigms, moving to a new scale or constraint rule still requires manual operator redesign or policy retraining.

\subsection{From LLM-assisted scheduling to autonomous LLM agents}

Recent studies integrate LLMs into scheduling at steadily increasing levels of algorithmic autonomy. At the schedule level, \textcite{kim} prompt ChatGPT to generate satellite mission schedules directly from specified constraints. Moving one level up, \textcite{construct} automate mathematical model construction, while \textcite{tristage} coordinate order-driven stages. In electromagnetic satellite scheduling, \textcite{jiangADC} pair divide-and-conquer search with an LLM that creates new candidates from elite solutions.

Another line of work shifts LLMs from solving single instances to evolving reusable heuristics~\parencite{llm4ad_survey}. FunSearch~\parencite{fun} and Evolution of Heuristics (EoH)~\parencite{eoh} evolve heuristic code using evaluator scores inside fixed skeletons. ReEvo extends this hyper-heuristic loop by adding reflective feedback to guide search~\parencite{ye2024reevo}. Recent extensions broaden this approach from a single priority function to complementary heuristic sets in EoH-S~\parencite{eohs} and to hierarchical representations for cross-task heuristic design~\parencite{hierarchical_ahd}. Satellite studies apply similar loops to bilevel evolution~\parencite{bom} and dispatching rules~\parencite{dispatch}. \textcite{evalns} also use LLMs to evolve destroy operators inside an ALNS framework. To remove fixed templates, AgentAD organizes specialized roles into a preset design, optimization, and testing pipeline~\parencite{agentad}. By contrast, tool-augmented LLM agents interact with files and shell commands inside an open executable workspace~\parencite{swe}. This autonomy widens the algorithmic search space from local priority functions to complete, multi-stage solvers built from scratch.

\subsection{Benchmarking methodology in planning and agentic optimization}

Reliable benchmarking requires controlled instance generators, clear resource budgets, and fair comparison protocols. In unmanned aerial vehicle path planning, \textcite{uavBenchmark} generate diverse problem instances and compare global optimizers across varying budgets. For agile satellites, EOSpython provides a configurable framework for scenario generation and schedule solving~\parencite{eospython}. AEOS-Bench~\parencite{aeosbench} and EOS-Bench~\parencite{eosbench} evaluate scheduling solutions across realistic satellite scenarios. Because they assess final schedules rather than solver synthesis, they do not measure agent development cost or search-space effects.

For automated algorithm design, LLM4AD provides a unified platform that integrates evolutionary search methods, task suites, and sandboxed evaluation~\parencite{llm4ad}. Recent benchmarks further evaluate how LLM agents write and refine algorithms across multiple rounds. ALE-Bench tracks long-horizon algorithm engineering with repeated test runs~\parencite{alebench}. AlgoTune measures whether agents can accelerate general numerical programs under execution checks~\parencite{algotune}. HeuriGym~\parencite{heurigym} and CO-Bench~\parencite{cobench} test agent-crafted heuristics and solvers on classic combinatorial optimization tasks. Unlike MSEOSP, these testbeds do not couple continuous start-time windows, angle-dependent slewing, and satellite resource budgets. They also do not place function-level evolution and open-workspace LLM agents under identical instances and runtime limits.

\section{Multi-satellite Earth observation scheduling}
\label{sec:problem}
\begin{figure}[pos=!htbp]
    \centering
    \includegraphics[width=\linewidth]{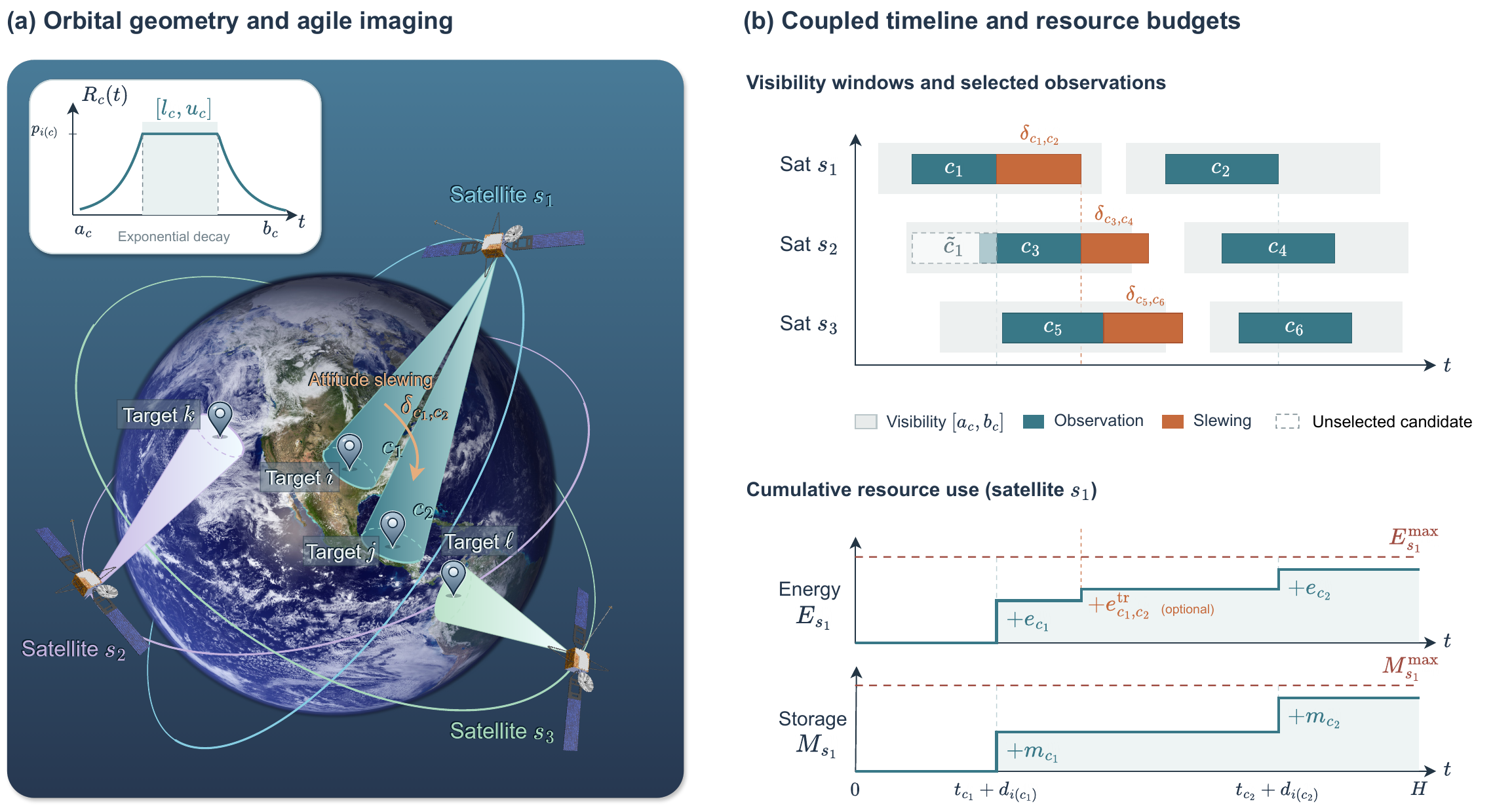}
    \caption{Physical geometry and coupled constraints of the multi-satellite Earth observation scheduling problem (MSEOSP). (a) Agile satellites observe ground targets along orbital tracks, with attitude-slewing transitions $\delta_{c,c'}$ and exponentially decaying reward $R_c(t)$ outside the preferred start interval $[l_c,u_c]$. (b) Candidate visibility windows, selected observations, and slewing gaps share a planning horizon $[0,H]$. The dashed empty window denotes an unselected candidate for the same target as $c_1$, illustrating the single-visit constraint. The aligned resource curves show cumulative energy use and stored data for satellite $s_1$, bounded by $E_{s_1}^{\max}$ and $M_{s_1}^{\max}$. Steps record completed observations and, where applicable, transition energy costs.}
    \label{fig:mseosp-physical-constraints}
\end{figure}

Figure~\ref{fig:mseosp-physical-constraints} illustrates the observation geometry and scheduling constraints.
Multi-satellite Earth observation scheduling seeks a feasible schedule that maximizes total reward from observing ground targets~\parencite{survey,profit}:

\begin{equation}
    y^* \in \arg\max_{y \in \mathcal{F}(I)} f_I(y),
    \label{eq:objective}
\end{equation}
where $I$ is a scheduling instance, $y$ specifies the selected observations and their start times, and $\mathcal{F}(I)$ is the set of feasible schedules. Each instance provides a set of observation tasks $\mathcal{T}$, a set of satellites $\mathcal{S}$, and a set of candidate observation windows $\mathcal{C}$ over a planning horizon $[0, H]$.

Each task $i \in \mathcal{T}$ has a base reward $p_i > 0$, an observation duration $d_i > 0$, a release time $r_i$, a deadline $D_i$, and a maximum visit limit $v_i$. Each candidate $c \in \mathcal{C}$ associates a task $i(c) \in \mathcal{T}$ with a satellite $s(c) \in \mathcal{S}$ and a visibility window $[a_c, b_c] \subseteq [0, H]$. A task may have multiple candidate windows across one or more satellites. For each satellite $s \in \mathcal{S}$, we denote its candidate set by $\mathcal{C}_s = \{c \in \mathcal{C} : s(c) = s\}$.

The scheduler selects candidates via binary variables $x_c \in \{0, 1\}$ and assigns a continuous start time $t_c \in [0, H]$ to each selected candidate. The resulting schedule is $y = (x, t)$, and its total objective value is

\begin{equation}
    f_I(y) = \sum_{c \in \mathcal{C}} R_c(t_c)\, x_c.
    \label{eq:schedule-reward}
\end{equation}
Here, $R_c(t)$ is the reward earned by starting candidate $c$ at time $t$. In the time-dependent reward setting, a candidate may have a preferred start interval $[l_c, u_c]$ with decay rate $\kappa \ge 0$, whereas candidates without a preferred interval keep a constant reward:

\begin{equation}
    R_c(t) = \begin{cases} p_{i(c)} \exp\!\left[-\kappa \max\{l_c - t,\, 0,\, t - u_c\}\right], & \text{if } [l_c, u_c] \text{ is specified}, \\ p_{i(c)}, & \text{otherwise.} \end{cases}
    \label{eq:window-reward}
\end{equation}

A feasible schedule $y \in \mathcal{F}(I)$ must satisfy time-window, visit-limit, attitude-slewing, and onboard resource constraints. First, each selected observation must fit completely inside both its visibility window and the task's allowed time interval:

\begin{equation}
    x_c = 1 \;\Rightarrow\; \max\{a_c, r_{i(c)}\} \le t_c \le \min\{b_c, D_{i(c)}\} - d_{i(c)}, \quad \forall c \in \mathcal{C}.
    \label{eq:observation-window}
\end{equation}

Second, total selections for each task across all satellites cannot exceed its visit limit $v_i$:

\begin{equation}
    \sum_{c \in \mathcal{C} : i(c) = i} x_c \le v_i, \quad \forall i \in \mathcal{T}.
    \label{eq:visit-limit}
\end{equation}
Setting $v_i = 1$ enforces single-visit scheduling, allowing each task to be observed at most once.

Third, consecutive observations on the same satellite must allow sufficient time for preparation and attitude slewing~\parencite{alns}. For each satellite $s \in \mathcal{S}$, let $n_s = \sum_{c \in \mathcal{C}_s} x_c$ be the number of selected observations, and let $\pi_s = (c_{s,1}, c_{s,2}, \dots, c_{s,n_s})$ be their chronologically ordered sequence satisfying $t_{c_{s,1}} \le t_{c_{s,2}} \le \dots \le t_{c_{s,n_s}}$. Every consecutive pair must satisfy

\begin{equation}
    t_{c_{s,q}} + d_{i(c_{s,q})} + \delta_{c_{s,q}, c_{s,q+1}} \le t_{c_{s,q+1}}, \quad \forall s \in \mathcal{S},\; q \in \{1, \dots, n_s - 1\},
    \label{eq:transition-time}
\end{equation}
where $\delta_{c, c'} \ge 0$ is the transition time between candidates $c$ and $c'$ defined by the instance's maneuver model.

Fourth, cumulative energy and storage consumption must stay within each satellite's onboard capacities~\parencite{cp}. Let $e_c \ge 0$ and $m_c \ge 0$ denote the energy consumed and data volume produced by observation $c$, and let $e^{\mathrm{tr}}_{c, c'} \ge 0$ denote the optional transition energy cost from $c$ to $c'$. Each satellite $s \in \mathcal{S}$ must obey its energy budget $E_s^{\max}$ and storage capacity $M_s^{\max}$:

\begin{equation}
    \sum_{c \in \mathcal{C}_s} e_c\, x_c + \sum_{q=1}^{n_s - 1} e^{\mathrm{tr}}_{c_{s,q}, c_{s,q+1}} \le E_s^{\max}, \quad \forall s \in \mathcal{S},
    \label{eq:energy-budget}
\end{equation}

\begin{equation}
    \sum_{c \in \mathcal{C}_s} m_c\, x_c \le M_s^{\max}, \quad \forall s \in \mathcal{S}.
    \label{eq:storage-budget}
\end{equation}

Finally, the decision variables satisfy

\begin{equation}
    x_c \in \{0, 1\}, \quad t_c \in [0, H], \quad \forall c \in \mathcal{C}.
    \label{eq:decision-domain}
\end{equation}

Our instance generator supports optional extensions, including solar recharging, ground downlinks, imaging modes, spectral bands, and blackouts. The core benchmark experiments in Section~\ref{sec:experiments} activate visibility windows, single-visit limits ($v_i = 1$), attitude slewing transitions, and linear horizon-level energy and storage budgets as formulated in Equations~\eqref{eq:objective}--\eqref{eq:decision-domain}.

Solving an instance therefore requires selecting observations, assigning them to satellites, and placing them in time. These decisions are tightly coupled: selecting one observation changes the time and resources available for others, and shifting its start time can alter both its reward and its compatibility with nearby observations. Given an instance and a runtime budget, a solver returns a schedule $y$, which the evaluator verifies against Equations~\eqref{eq:observation-window}--\eqref{eq:decision-domain} and scores using Equation~\eqref{eq:schedule-reward}.

\section{LLM Agents for Satellite Scheduling}
\label{sec:protocol}

In this section, we describe how LLM agents develop scheduling solvers for MSEOSP. Section~\ref{sec:agenteos-workflow} defines the iterative development workflow of AgentEOS, and Section~\ref{sec:agenteos-challenges} discusses the main challenges in evaluating these agentic systems.

\subsection{AgentEOS Workflow}
\label{sec:agenteos-workflow}

Function-level evolution relies on a fixed outer loop that calls an LLM to rewrite a priority rule~\parencite{fun}. Multi-agent frameworks like AgentAD~\parencite{agentad} add solver generation and testing, but follow a fixed role sequence. In AgentEOS, an LLM agent autonomously chooses its analysis, coding, testing, and debugging steps inside a workspace for EOS solver development. Rather than mapping a prompt directly to a final function in one step, each development round $k$ involves a flexible sequence of intermediate actions before the agent submits a candidate solver $A^{(k)}$:

\[
    (\mathcal{I}, \mathcal{H}_{k-1}) \longrightarrow a_{k,1} \longrightarrow \cdots \longrightarrow a_{k,M} \longrightarrow A^{(k)} \longrightarrow b^{(k)}.
\]
Here, $\mathcal{I}$ represents the problem specification, $\mathcal{H}_{k-1}$ is the history of previous evaluations, $a_{k,m}$ denotes an internal action chosen by the agent, and $b^{(k)}$ is the feedback returned by the evaluator.

\begin{figure}[pos=!htbp]
    \centering
    \includegraphics[width=\linewidth]{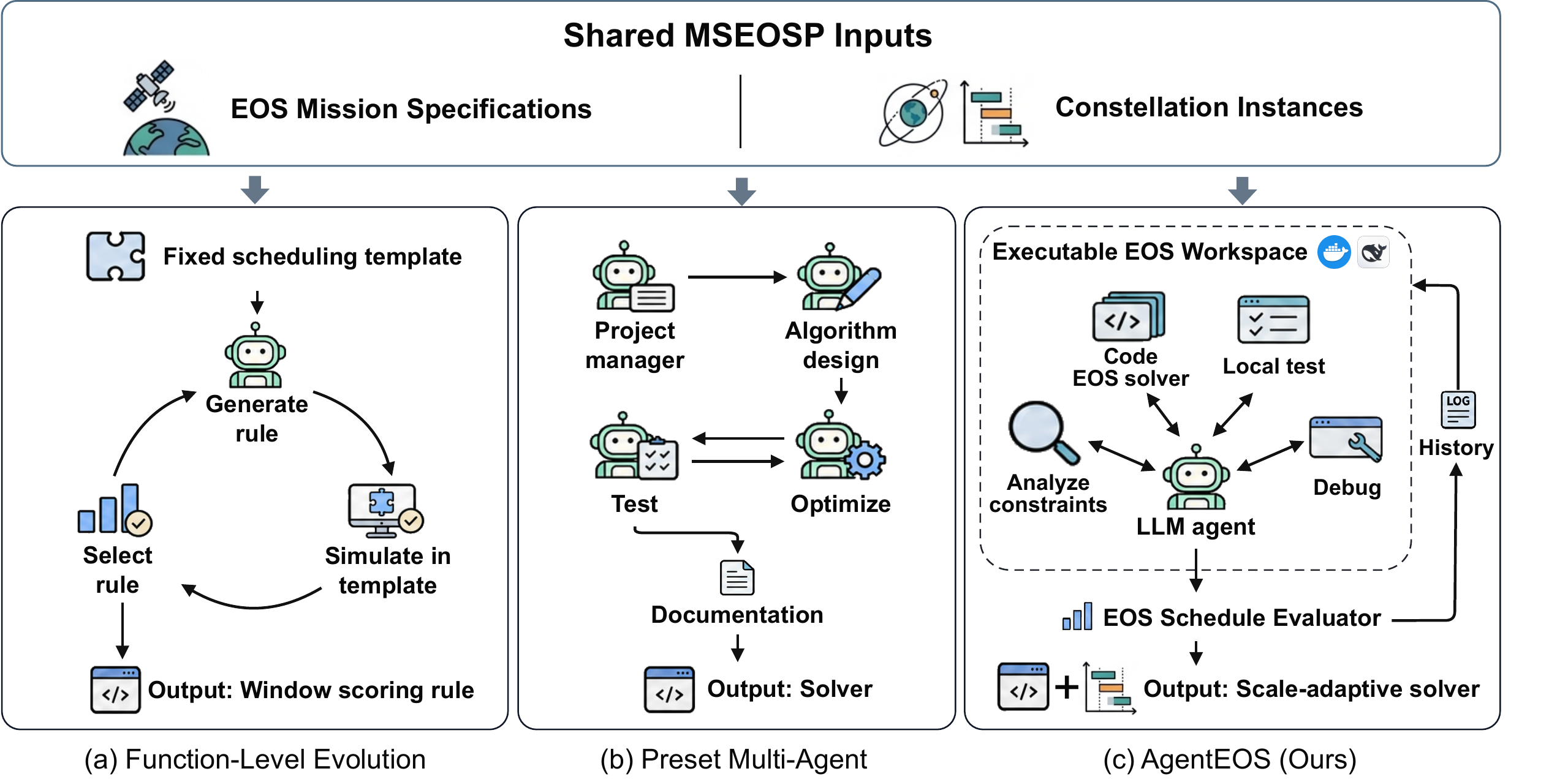}
    \caption{Paradigms for automated solver development in multi-satellite Earth observation scheduling under shared mission specifications and constellation instances. (a) Function-level evolution updates a window priority rule inside a fixed scheduling template using scalar scores. (b) A preset multi-agent pipeline passes mission inputs through fixed design, optimization, testing, and documentation roles. (c) AgentEOS operates in an executable workspace, selects its own analysis, coding, local testing, and debugging actions, and refines a complete solver using reward, constraint-violation, and runtime feedback from the EOS schedule evaluator.}
    \label{fig:agenteos-workflow}
\end{figure}

As shown in Figure~\ref{fig:agenteos-workflow}(c), the agent chooses its actions during each development round. Typical actions include reading the problem model, analyzing previous bottlenecks, and writing a complete solver from scratch. The agent can also run small tests to check constraint feasibility and execution speed. Based on these tests, the agent can adjust its search strategy and time complexity before submitting $A^{(k)}$ for evaluation.

This setup fundamentally changes the role of the language model. Instead of acting as a static text generator inside a predefined heuristic, the agent manages the entire algorithm design process. Classical OR techniques, such as greedy construction, dynamic programming (DP), and neighborhood search, are no longer external hard-coded templates. Instead, they become building blocks that the agent can freely implement, combine, and tune within its code.

\subsection{Challenges in Evaluating AgentEOS Systems}
\label{sec:agenteos-challenges}

Giving the agent full control over solver development also makes fair evaluation more difficult. In practice, the quality of the final solver $\hat{A}$ depends not only on the LLM, but also on several system-level factors:

\begin{itemize}
    \item \textbf{Algorithmic search space:}  Methods restricted to a fixed code skeleton can only adjust local priority rules within a preset heuristic~\parencite{fun}. In contrast, allowing an agent to write complete solvers from scratch opens a much broader search space. The agent can freely design global state transitions, multi-stage pipelines, and custom neighborhood structures.

    \item \textbf{Evaluation feedback:} An evaluator that only returns a single average score provides limited guidance for improving the algorithm. In contrast, instance-level scores, constraint violation logs, and runtime profiles help the agent identify algorithmic bottlenecks. Using these signals, the agent can refine its state transitions, adjust pruning rules, or add local search operators.

    \item \textbf{The agent harness:} The execution framework manages context history, file editing, and command execution across multiple interaction rounds~\parencite{swe}. ALE-Bench supports repeated test runs during algorithm development~\parencite{alebench}, and AlgoTune evaluates the speed of agent-written numerical programs~\parencite{algotune}. This multi-round stability is essential for iterative algorithm design. It allows the agent to progressively evolve a simple initial heuristic into a complex, multi-stage solver without losing track of prior insights.
\end{itemize}

Because of these interacting factors, end-to-end scores from different studies cannot be compared directly if they use different search spaces or feedback formats. A high score alone does not tell us whether an improvement comes from a stronger LLM, greater structural freedom, or better feedback-driven reflection.

These challenges motivate the design of our benchmark. First, we provide a unified evaluation environment with consistent datasets, runtime limits, and scoring rules. This allows fair comparisons across exact solvers, metaheuristics, RL, LLM evolutionary frameworks, and AgentEOS systems. Second, fixing the evaluation pipeline lets us isolate how algorithmic search space and local testing affect solver performance.

\section{AgentEOS-Bench}
\label{sec:dataset}

\begin{figure}[pos=!htbp]
    \centering
    \includegraphics[width=\linewidth]{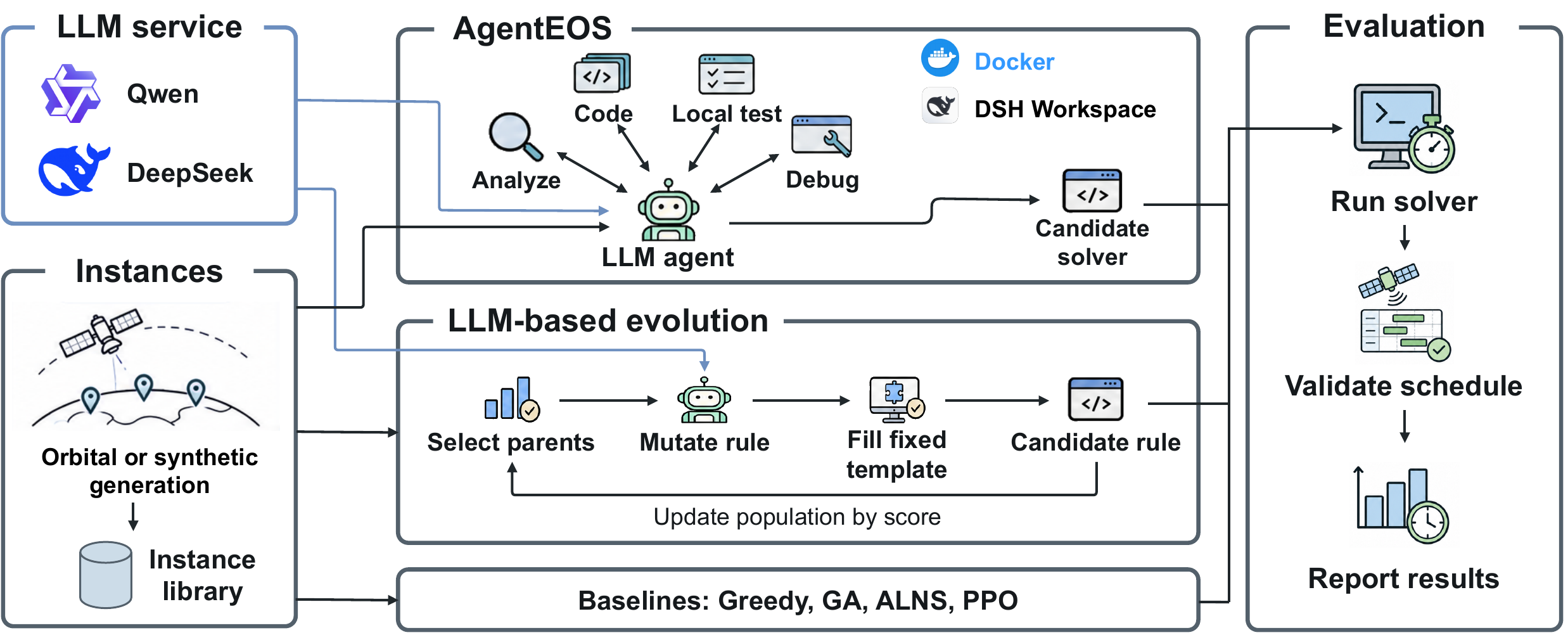}
    \caption{AgentEOS-Bench platform. AgentEOS uses an LLM agent with the DeepSeek Harness (DSH) to develop a complete solver in a Docker workspace. In function-level evolution, the language model generates priority functions for a fixed scheduling template. Both approaches are compared with OR and DRL baselines on identical instances using reward, runtime, feasibility, and development cost.}
    \label{fig:agenteos-platform}
\end{figure}

Figure~\ref{fig:agenteos-platform} shows how \textbf{AgentEOS-Bench} uses shared scheduling instances to compare agent-developed solvers, function-level evolution, and traditional baselines. We first introduce the configurable instance generator and generalization regimes. We then define the algorithmic search spaces and feedback signals available during solver development. Finally, we describe the evaluation metrics for schedule quality and development efficiency.

\subsection{Configurable Instance Generation and Generalization Regimes}
\label{sec:task-suite}

EOSpython supports configurable satellite scheduling scenarios~\parencite{eospython}. Similarly, AgentEOS-Bench includes a configurable instance generator. All generated instances follow the mathematical model in Section~\ref{sec:problem}, incorporating visible time windows, attitude slewing transitions, off-center reward decay, and dynamic resource limits.

The generator supports two complementary ways to construct scheduling scenarios:

\begin{itemize}
    \item \textbf{Orbital-Driven Generation:} Users can import real satellite two-line element (TLE) data~\parencite{tle} and specify custom ground target distributions. The generator propagates satellite orbits to produce realistic observation windows, slewing angles, solar charging periods, and ground station contact intervals.
    \item \textbf{Synthetic Parametric Generation:} Users can also generate synthetic instances by directly controlling key structural parameters. This mode allows systematic stress-testing of algorithms under varying conflict intensities and resource bottlenecks.
\end{itemize}

Across both modes, researchers can freely configure the problem scale and constraint tightness along four main dimensions. First, they can adjust the constellation and task scale by setting the number of satellites $\vert{}\mathcal{S}\vert{}$, the number of observation tasks $\vert{}\mathcal{T}\vert{}$, and the length of the planning horizon $H$. Second, they can control window conflict density through the average number of visible windows per task and the degree of temporal overlap along each satellite's timeline. Third, they can tune maneuvering agility via the attitude slewing speed coefficients, which control how strongly transition intervals $\delta_{c, c'}$ restrict consecutive observations. Fourth, they can vary resource tightness by adjusting the onboard battery capacity $E_s^{\max}$ and memory limit $M_s^{\max}$ relative to total task demand, as well as recharging and downlink frequencies.

By varying these generator parameters, AgentEOS-Bench constructs diverse task sets $\mathcal{D}$ to evaluate solver development across three main scenarios:

\begin{itemize}
    \item \textbf{Standard-Scale Scheduling:} Evaluating how effectively an agent designs high-reward algorithms under coupled time windows, slewing transitions, and resource constraints.
    \item \textbf{Multi-Scale Scheduling:} Varying constellation and task sizes from small instances to large constellations. This tests whether the agent can adapt its algorithmic time complexity to larger search spaces within a fixed runtime limit.
    \item \textbf{Rule Adaptation:} Modifying operational rules or reward functions to test solver redesign under new specifications.
\end{itemize}

\subsection{Algorithmic Search Space and Feedback Design}
\label{sec:evaluation-protocol}

All LLM-based methods develop solvers on a target task set $\mathcal{D}$ under a configurable per-instance runtime limit $\tau$. Each method follows its standard stopping rule or time cap, while we record its formal evaluator queries $K$. Across all evaluations, candidate programs must act as general algorithmic solvers that compute schedules online from instance inputs, rather than hard-coding or caching precomputed solutions for specific instance IDs.

Evolutionary methods and LLM agents operate at different levels of algorithmic flexibility. To compare them fairly, the benchmark supports two search settings:

\begin{enumerate}
    \item \textbf{Heuristic Scoring Space (Function-Level):} The outer scheduling framework is fixed in advance. Models only rewrite a priority scoring function to rank candidate observation windows. This setting matches the function-level search space used in FunSearch~\parencite{fun}.
    \item \textbf{Full Algorithmic Space (Solver-Level):} No algorithm template is provided. The agent must design a complete solver from scratch to assign tasks and schedule start times within the runtime limit $\tau$. Implementations use standard Python and basic array operations (\texttt{NumPy})~\parencite{numpy} to ensure that performance gains come from algorithm design rather than external solver libraries.
\end{enumerate}

Rather than returning only a single average score, the benchmark evaluator $\mathcal{E}$ provides detailed performance signals after each evaluation round $k$. Specifically, the feedback $b^{(k)}$ includes: (i) the average reward $J(A^{(k)})$ and per-instance rewards $R_j^{(k)}$; (ii) a binary feasibility indicator $\phi_j^{(k)} \in \{0, 1\}$; (iii) a feasibility report $\varepsilon_j^{(k)}$ identifying any violated constraints or runtime errors; and (iv) the execution time $\ell_j^{(k)}$ on each instance. Through iterative evaluation on $\mathcal{D}$, these signals enable feedback-driven reflection, guiding the agent to identify algorithmic bottlenecks and select its best-performing solver $\hat{A}$.

\subsection{Performance and Efficiency Metrics}
\label{sec:evaluation-metrics}

AgentEOS-Bench evaluates each method along two dimensions: the scheduling performance of the best discovered solver $\hat{A}$ on the target task set $\mathcal{D}$ and the computational cost of the development process.

On instance $I_j \in \mathcal{D}$, a solver earns $f_{I_j}(y_j)$ only if it returns a feasible schedule ($\phi_{I_j}(y_j)=1$) before the hard timeout. If the program times out, crashes, or violates any constraint, its instance score $R_{\mathcal{E}}(\hat{A}, I_j; \tau)$ is zero. For large-scale NP-hard scheduling instances, computing exact optimal solutions within a practical time limit is intractable~\parencite{cp}. For single-visit tasks ($v_i = 1$), we normalize each reward by the total value of visible tasks, $U_j = \sum_{i \in \mathcal{T}_j^+} p_i$. Specifically, schedule quality on a task set $\mathcal{D}$ is measured by the Average Reward ($J$) and the Normalized Reward Ratio ($\bar{J}$):

\begin{equation}
    J(\hat{A}) = \frac{1}{\vert{}\mathcal{D}\vert{}} \sum_{I_j \in \mathcal{D}} R_{\mathcal{E}}(\hat{A}, I_j; \tau), \qquad \bar{J}(\hat{A}) = \frac{1}{\vert{}\mathcal{D}\vert{}} \sum_{I_j \in \mathcal{D}} \frac{R_{\mathcal{E}}(\hat{A}, I_j; \tau)}{U_j} \times 100\%.
    \label{eq:normalized-score}
\end{equation}
Here, $U_j$ serves as a solver-independent reference scale representing the total task value pool of instance $I_j$. Beyond reward values, solver reliability and speed are evaluated using two additional metrics: the Feasibility Rate $\text{Feas.}(\hat{A}) = \frac{1}{\vert{}\mathcal{D}\vert{}}\sum_{I_j \in \mathcal{D}} \phi_{I_j}(y_j)$ and the Average Execution Time $\bar{\ell}(\hat{A}) = \frac{1}{\vert{}\mathcal{D}\vert{}}\sum_{I_j \in \mathcal{D}} \ell_j$ per instance.

Meanwhile, the search cost of automated solver design is quantified by three metrics during the development phase: (i) the number of formal evaluations $K$; (ii) the total development wall-clock time $T_{\text{dev}}$; and (iii) the total token consumption across all LLM calls. Together, these metrics capture the trade-off between final solver quality and development cost.

\subsection{Interactive Visualization and Schedule Inspection}
\label{sec:interactive-visualization}

\begin{figure}[pos=htbp]
    \centering
    \includegraphics[width=\linewidth]{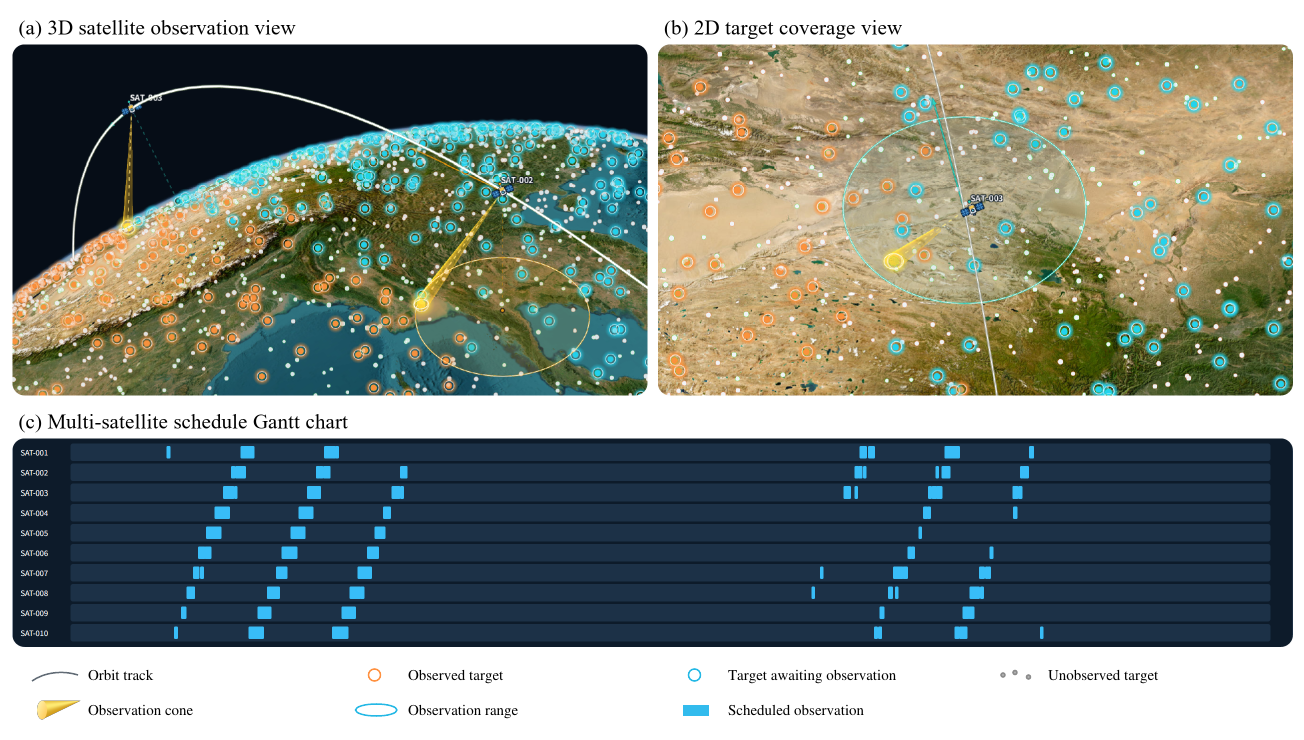}
    \caption{Interactive visualization and schedule inspection in AgentEOS-Bench. (a) A 3D view of satellite orbits, ground targets, and observation cones. (b) A 2D view of targets and the satellite observation range. Orange markers indicate observed targets, blue markers indicate targets awaiting observation, and gray markers indicate unobserved targets. The large blue circle shows the observation range. (c) A multi-satellite Gantt chart with blue blocks indicating scheduled observations.}
    \label{fig:interactive-visualization}
\end{figure}

Alongside numerical metrics, AgentEOS-Bench includes an interactive visualization interface for inspecting scheduling instances and generated plans. As illustrated in Figure~\ref{fig:interactive-visualization}, the interface synchronizes three views on a shared scenario. A 3D globe displays satellite orbits, sensor imaging swaths, and ground target locations. A 2D map projects satellite ground tracks and distinguishes scheduled targets from unscheduled ones. A multi-satellite Gantt chart shows candidate visibility windows and scheduled observations.

This interface serves two practical purposes during benchmark analysis. First, it supports spatial-temporal feasibility verification by letting researchers check window alignment, slewing gaps, and target coverage directly. Second, it aids qualitative diagnosis of solver behaviors across different methods. By comparing schedules on the same instance, users can see how solvers resolve window conflicts and balance satellite workloads.

\section{Experiments}
\label{sec:experiments}

We evaluate autonomous solver development on AgentEOS-Bench across six problem scales. Section~\ref{sec:exp-setup} describes the datasets, baselines, and evaluation setup. Section~\ref{sec:main-results} compares scheduling performance and development cost across methods. Section~\ref{sec:ablations-analysis} presents mechanism ablations and inspects the generated solvers. Section~\ref{sec:generalization-robustness} tests unseen-instance generalization, cross-scale transfer, and robustness to decoupled resource constraints.

\subsection{Experimental Setup}
\label{sec:exp-setup}

Using the generator from Section~\ref{sec:task-suite}, we construct a task set $\mathcal{D}$ with six scales from \texttt{200-3} to \texttt{2000-10}. Table~\ref{tab:dataset} lists the task count, satellite count, mean window count, and instance count for each scale. Each scale contains five instances, and the mean window count grows from 505.4 to 16,552.8.

\begin{table}[htbp]
    \centering
    \caption{Configuration of task set $\mathcal{D}$ in AgentEOS-Bench.}
    \label{tab:dataset}
    \small
    \setlength{\tabcolsep}{4pt}
    \renewcommand{\arraystretch}{1.15}
    \begin{tabular}{lccccc}
        \toprule
        \begin{tabular}[c]{@{}c@{}}\textbf{Tier}\end{tabular} & \begin{tabular}[c]{@{}c@{}}\textbf{Tasks}\\$|\mathcal{T}|$\end{tabular} & \begin{tabular}[c]{@{}c@{}}\textbf{Satellites}\\$|\mathcal{S}|$\end{tabular} & \begin{tabular}[c]{@{}c@{}}\textbf{Mean Windows}\\$|\mathcal{C}|$\end{tabular} & \begin{tabular}[c]{@{}c@{}}\textbf{Instances}\\$N$\end{tabular} & \begin{tabular}[c]{@{}c@{}}\textbf{Time Limit}\\$\tau$\end{tabular} \\
        \midrule
        \texttt{200-3}                 & 200                            & 3                              & 505.4                          & 5                              & 60 s                           \\
        \texttt{300-3}                 & 300                            & 3                              & 741.4                          & 5                              & 60 s                           \\
        \texttt{500-4}                 & 500                            & 4                              & 1658.8                         & 5                              & 60 s                           \\
        \texttt{800-5}                 & 800                            & 5                              & 3322.4                         & 5                              & 60 s                           \\
        \texttt{1600-8}                & 1600                           & 8                              & 10631.0                        & 5                              & 60 s                           \\
        \texttt{2000-10}               & 2000                           & 10                             & 16552.8                        & 5                              & 60 s                           \\
        \bottomrule
    \end{tabular}
\end{table}

We compare two AgentEOS setups against eight baselines from three method families:
\begin{enumerate}
    \item \textbf{Traditional OR Baselines:} \textbf{Greedy} sorts candidate windows by reward rate and start time. \textbf{GA}~\parencite{ga} uses task-sequence encoding with feasibility repair. \textbf{ALNS}~\parencite{alns} applies multiple destroy and regret-insertion operators.
    \item \textbf{DRL:} \textbf{PPO}~\parencite{ppo,satppo} models window selection as a Markov decision process~\parencite{satmdp}. It uses dynamic action masking to filter out infeasible transitions.
    \item \textbf{Evolutionary and Multi-Agent LLM Frameworks:} We adapt \textbf{FunSearch}~\parencite{fun}, \textbf{EoH}~\parencite{eoh}, and \textbf{ReEvo}~\parencite{ye2024reevo} to our benchmark. We also include \textbf{AgentAD}~\parencite{agentad}, a recent LLM-based multi-agent framework for MSEOSP.
    \item \textbf{AgentEOS Configurations:} We pair the \textbf{DSH} with two representative models. These are the frontier model \textbf{DeepSeek + DSH} and the open-weight model \textbf{Qwen3.8-27B + DSH}.
\end{enumerate}

Every solver runs under a single-instance time limit of $\tau = 60$ seconds. Recorded runtimes include wrapper and exit overhead, so 60 s runs can slightly exceed 60.0 s. Each LLM-based method develops a solver separately for each scale. For every scale, we report the mean normalized reward $\bar{J}$ and mean runtime $\bar{\ell}$ across its five instances. All benchmark instances use the orbital-driven generator with synthetic target sets. They activate time windows, slewing transitions, single-visit limits, and horizon-level energy and storage budgets. All evolutionary baselines use DeepSeek v4.1 flash as their backend LLM. DSH equips DeepSeek v4.1 flash and Qwen3.8-27B with file editing and shell execution in a Docker workspace. Evolutionary baselines run for their standard generation budgets (40--320 formal evaluations). DSH agents stop upon submitting a verified solver or reaching the development time cap.

\subsection{Main Performance and Development Efficiency}
\label{sec:main-results}

\paragraph{Scheduling reward and runtime.}
Table~\ref{tab:main_results} reports the scheduling reward and runtime of all ten methods across the six scales. As problem size grows from \texttt{200-3} to \texttt{2000-10}, normalized reward drops for every method due to heavier task demand and conflicts. Across all six scales, DeepSeek + DSH ranks first or tied for first in normalized reward. Qwen3.8-27B + DSH ties for the highest reported reward on \texttt{200-3} and \texttt{1600-8}.

\begin{table}[htbp]
    \centering
    \caption{Scheduling performance across six task-set scales. Reward and runtime are averaged over five instances per scale.}
    \label{tab:main_results}
    \small
    \setlength{\tabcolsep}{3pt}
    \renewcommand{\arraystretch}{1.15}
    \begin{tabular}{@{}lrrrrrrrrrrrr@{}}
        \toprule
        \multirow{2}{*}[-\dimexpr(\aboverulesep+\belowrulesep+\cmidrulewidth)/2\relax]{\textbf{Method}} & \multicolumn{2}{c}{\texttt{200-3}} & \multicolumn{2}{c}{\texttt{300-3}} & \multicolumn{2}{c}{\texttt{500-4}} & \multicolumn{2}{c}{\texttt{800-5}} & \multicolumn{2}{c}{\texttt{1600-8}} & \multicolumn{2}{c}{\texttt{2000-10}}                                                                                                             \\
        \cmidrule(lr){2-3}\cmidrule(lr){4-5}\cmidrule(lr){6-7}\cmidrule(lr){8-9}\cmidrule(lr){10-11}\cmidrule(lr){12-13}
                                                                                                        & $\bar{J}$ (\%)                     & $\bar{\ell}$ (s)                   & $\bar{J}$ (\%)                     & $\bar{\ell}$ (s)                   & $\bar{J}$ (\%)                      & $\bar{\ell}$ (s)                     & $\bar{J}$ (\%) & $\bar{\ell}$ (s) & $\bar{J}$ (\%) & $\bar{\ell}$ (s) & $\bar{J}$ (\%) & $\bar{\ell}$ (s) \\
        \midrule
        Greedy                                                                                          & 92.04                              & \textbf{0.13}                      & 73.19                              & \textbf{0.27}                      & 61.52                               & 0.91                                 & 50.71          & \textbf{2.47}    & 42.45          & \textbf{13.39}   & 42.09          & 26.50            \\
        GA                                                                                              & 92.43                              & 23.49                              & 74.27                              & 33.42                              & 61.62                               & 60.02                                & 50.71          & 60.01            & 42.45          & 60.01            & 42.09          & 60.02            \\
        ALNS                                                                                            & 92.32                              & 60.21                              & 73.75                              & 60.01                              & 61.86                               & 60.01                                & 51.04          & 60.01            & 42.82          & 60.02            & 42.09          & 60.02            \\
        \midrule
        PPO                                                                                             & 92.02                              & 2.15                               & 73.02                              & 1.08                               & 61.47                               & 4.43                                 & 50.40          & 8.76             & 42.15          & 40.84            & 41.89          & 60.02            \\
        \midrule
        FunSearch                                                                                       & 92.84                              & 58.34                              & 75.20                              & 59.03                              & 64.37                               & 58.14                                & 54.04          & 59.04            & 46.65          & 59.05            & 46.29          & 59.08            \\
        EoH                                                                                             & 92.92                              & 58.55                              & 75.33                              & 58.47                              & 64.36                               & 58.92                                & 54.06          & 59.31            & 46.63          & 58.62            & 46.28          & 59.26            \\
        ReEvo                                                                                           & 92.86                              & 58.27                              & 75.21                              & 58.77                              & 64.36                               & 58.94                                & 54.01          & 27.91            & 46.63          & 53.54            & 46.29          & 59.08            \\
        AgentAD                                                                                         & 91.93                              & 1.95                               & 74.89                              & 2.34                               & 58.03                               & 45.24                                & 53.98          & 36.28            & 46.15          & 57.81            & 43.19          & 19.13            \\
        \midrule
        \begin{tabular}[c]{@{}l@{}}Qwen3.8-27B\\+ DSH\end{tabular}                                                                  & \textbf{92.98}                     & 3.92                               & 75.37                              & 2.44                               & 64.37                               & 54.75                                & 54.09          & 15.43            & \textbf{46.71} & 46.56            & 46.28          & \textbf{0.82}    \\
        \addlinespace[2pt]
        \begin{tabular}[c]{@{}l@{}}DeepSeek\\+ DSH\end{tabular}                                                                  & \textbf{92.98}                     & 1.18                               & \textbf{75.42}                     & 55.52                              & \textbf{64.46}                      & \textbf{0.79}                        & \textbf{54.11} & 57.44            & \textbf{46.71} & 57.80            & \textbf{46.40} & 52.19            \\
        \bottomrule
    \end{tabular}
\end{table}

Traditional OR and DRL baselines fall behind the LLM-based methods, especially at larger scales. On \texttt{200-3}, Greedy, GA, ALNS, and PPO stay within one percentage point (pp) of DeepSeek + DSH. From \texttt{800-5} to \texttt{2000-10}, this gap widens to over three to four pp. Greedy stays fast, taking 0.13 s on \texttt{200-3} and 26.50 s on \texttt{2000-10}. By contrast, ALNS hits the 60 s time limit on all six scales, and GA reaches 60 s from \texttt{500-4} onward. From \texttt{800-5} onward, GA cannot improve upon Greedy, and ALNS matches Greedy on \texttt{2000-10}. PPO runs quickly on smaller scales but scores slightly below Greedy at every scale.

Among evolutionary LLM baselines, FunSearch, EoH, and ReEvo achieve strong and closely matched rewards. Across all six scales, their mean normalized rewards are 63.23\%, 63.26\%, and 63.23\%, respectively. However, they nearly exhaust the 60 s runtime limit on most scales, averaging 52.75 s to 58.86 s per instance. AgentAD runs faster on several scales, but its reward is lower and less stable. In particular, it drops to 58.03\% on \texttt{500-4} and 43.19\% on \texttt{2000-10}.

Across the six scales, DeepSeek + DSH and Qwen3.8-27B + DSH reach mean normalized rewards of 63.35\% and 63.30\%. Their mean runtimes are 37.49 s and 20.65 s per instance, respectively.

To benchmark against an exact solver, we run CP-SAT under the same 60 s limit on the three smallest scales. Table~\ref{tab:cpsat} compares CP-SAT with DeepSeek + DSH and reports both millisecond-grid discrete bounds and continuous resource bounds. CP-SAT solves all five \texttt{200-3} instances within 60 s, averaging 12.74 s. However, it hits the 60 s limit on two \texttt{300-3} instances and four \texttt{500-4} instances. DeepSeek + DSH beats CP-SAT in mean profit on \texttt{300-3} (1259.2 vs.\ 1258.8) and \texttt{500-4} (1804.2 vs.\ 1803.4). On \texttt{500-4}, it also runs 69 times faster than CP-SAT (0.79 s vs.\ 54.45 s).

\begin{table}[!htbp]
    \centering
    \caption{Comparison with 60 s CP-SAT on three scales (five instances each). Profits are raw means; timeouts count instances hitting 60 s.}
    \label{tab:cpsat}
    \small
    \setlength{\tabcolsep}{4pt}
    \renewcommand{\arraystretch}{1.15}
    \begin{tabular*}{\linewidth}{@{}l@{\extracolsep{\fill}}ccccccc@{}}
        \toprule
        & \multicolumn{3}{c}{\textbf{CP-SAT}} & \multicolumn{2}{c}{\textbf{DeepSeek + DSH}} & \multicolumn{2}{c}{\textbf{Upper bound}} \\
        \cmidrule(lr){2-4}\cmidrule(lr){5-6}\cmidrule(l){7-8}
        \textbf{Scale} & \textbf{Profit} & \textbf{Time (s)} & \textbf{60 s hits} & \textbf{Profit} & \textbf{Time (s)} & \textbf{Discrete} & \textbf{Continuous} \\
        \midrule
        \texttt{200-3} & 999.8                  & 12.74                    & 0/5                & 999.8                    & 1.18                       & 999.8                & 1000.6                 \\
        \texttt{300-3} & 1258.8                 & 26.60                    & 2/5                & 1259.2                   & 55.52                      & 1259.2               & 1261.6                 \\
        \texttt{500-4} & 1803.4                 & 54.45                    & 4/5                & 1804.2                   & 0.79                       & 1804.2               & 1807.4                 \\
        \bottomrule
    \end{tabular*}
\end{table}

\begin{figure}[pos=!htb]
    \centering
    \includegraphics[width=\linewidth]{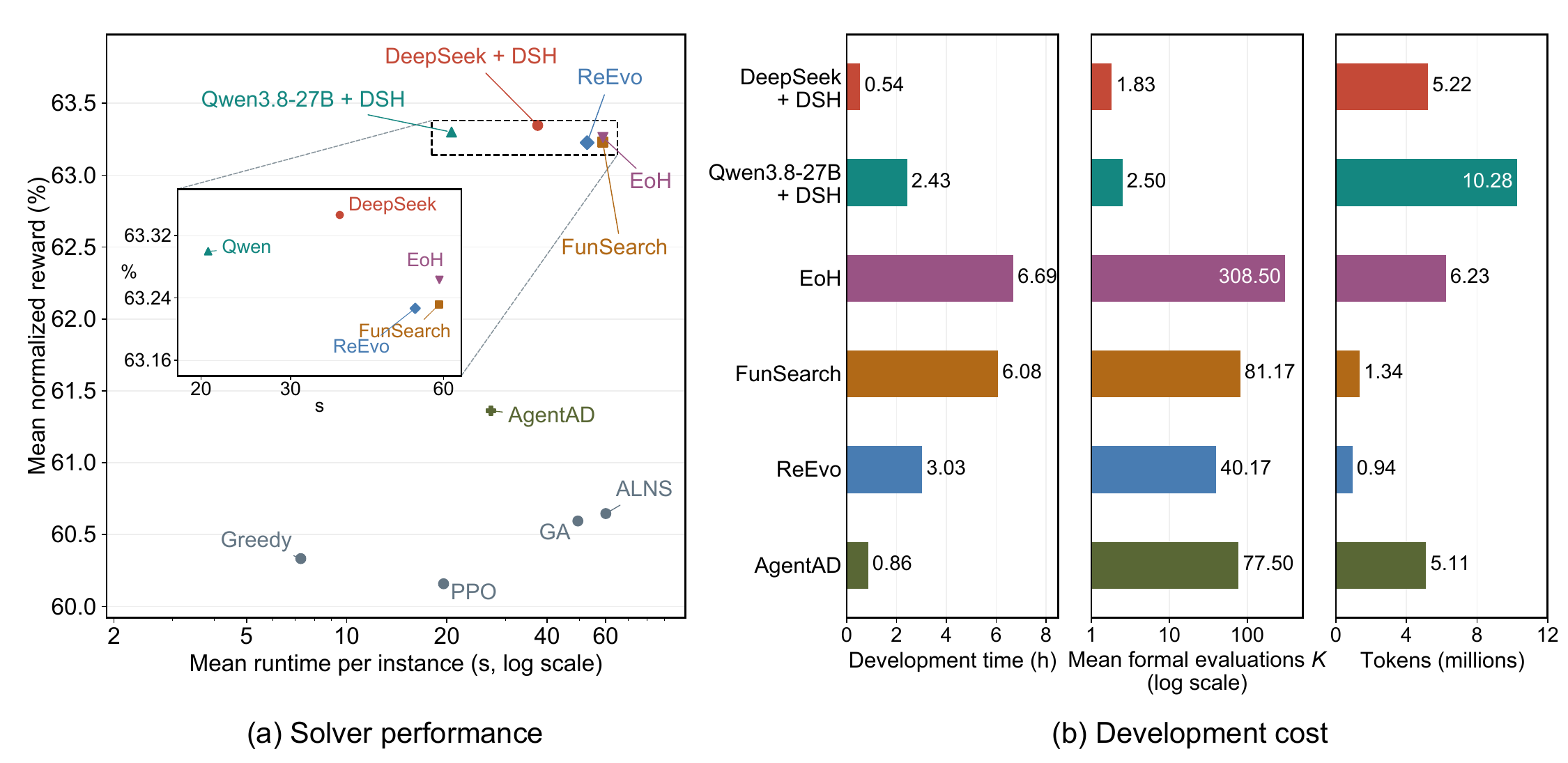}
    \caption{Solver performance and development cost, averaged equally across six task-set scales. (a) Mean normalized reward versus mean runtime per instance for ten methods. The inset shows the five highest-reward methods on the same logarithmic runtime scale. (b) Mean development time, mean number of formal evaluations $K$ (log scale), and mean token usage for the six LLM-based methods.}
    \label{fig:performance-development-cost}
\end{figure}

\paragraph{Development cost and runtime trade-offs.}
Table~\ref{tab:efficiency} reports development costs by scale, and Figure~\ref{fig:performance-development-cost} shows the six-scale averages. DeepSeek + DSH uses one or two formal evaluations per scale, and Qwen3.8-27B + DSH uses one to four. The evolutionary methods use between 40 (ReEvo) and 320 (EoH). Mean development time per scale is 0.54 hours for DeepSeek + DSH, 0.86 for AgentAD, and 2.43 for Qwen3.8-27B + DSH. In comparison, ReEvo takes 3.03 hours, FunSearch takes 6.08 hours, and EoH takes 6.69 hours.

\begin{table}[p]
    \centering
    \caption{Development efficiency and search cost across task-set scales.}
    \label{tab:efficiency}
    \small
    \setlength{\tabcolsep}{5pt}
    \renewcommand{\arraystretch}{1.15}
    \begin{tabular}{@{}llccc@{}}
        \toprule
        \textbf{Scale}                    & \textbf{Method}   & \textbf{Evals $K$} & \textbf{Dev Time}  & \textbf{Tokens (M)} \\
        \midrule
        \multirow{6}{*}{\texttt{200-3}}   & FunSearch         & 81                 & 4 h 14 m 38 s      & 1.14                \\
                                          & EoH               & 296                & 6 h 37 m 00 s      & 5.21                \\
                                          & ReEvo             & 40                 & 2 h 43 m 07 s      & \textbf{0.80}       \\
                                          & AgentAD           & 75                 & 20 m 35 s          & 4.84                \\
                                          & Qwen3.8-27B + DSH & \textbf{1}         & 3 h 15 m 51 s      & 14.38               \\
                                          & DeepSeek + DSH    & 2                  & \textbf{13 m 44 s} & 4.37                \\
        \midrule
        \multirow{6}{*}{\texttt{300-3}}   & FunSearch         & 82                 & 6 h 05 m 10 s      & 1.17                \\
                                          & EoH               & 320                & 3 h 21 m 44 s      & 5.73                \\
                                          & ReEvo             & 41                 & 2 h 57 m 39 s      & \textbf{0.78}       \\
                                          & AgentAD           & 75                 & \textbf{23 m 50 s} & 5.11                \\
                                          & Qwen3.8-27B + DSH & 2                  & 1 h 19 m 21 s      & 9.20                \\
                                          & DeepSeek + DSH    & \textbf{1}         & 33 m 09 s          & 7.38                \\
        \midrule
        \multirow{6}{*}{\texttt{500-4}}   & FunSearch         & 81                 & 6 h 27 m 00 s      & 1.24                \\
                                          & EoH               & 320                & 7 h 08 m 16 s      & 5.95                \\
                                          & ReEvo             & 40                 & 2 h 54 m 27 s      & \textbf{0.86}       \\
                                          & AgentAD           & 75                 & 1 h 18 m 18 s      & 6.08                \\
                                          & Qwen3.8-27B + DSH & 3                  & 3 h 57 m 49 s      & 13.37               \\
                                          & DeepSeek + DSH    & \textbf{2}         & \textbf{24 m 56 s} & 7.20                \\
        \midrule
        \multirow{6}{*}{\texttt{800-5}}   & FunSearch         & 81                 & 6 h 13 m 03 s      & 1.28                \\
                                          & EoH               & 314                & 7 h 22 m 46 s      & 6.22                \\
                                          & ReEvo             & 40                 & 2 h 54 m 53 s      & \textbf{0.90}       \\
                                          & AgentAD           & 80                 & 1 h 05 m 53 s      & 4.40                \\
                                          & Qwen3.8-27B + DSH & 3                  & 2 h 00 m 01 s      & 6.94                \\
                                          & DeepSeek + DSH    & \textbf{2}         & \textbf{34 m 25 s} & 4.91                \\
        \midrule
        \multirow{6}{*}{\texttt{1600-8}}  & FunSearch         & 81                 & 6 h 39 m 11 s      & 1.53                \\
                                          & EoH               & 300                & 7 h 32 m 15 s      & 6.73                \\
                                          & ReEvo             & 40                 & 3 h 17 m 58 s      & \textbf{1.07}       \\
                                          & AgentAD           & 80                 & 1 h 15 m 10 s      & 5.94                \\
                                          & Qwen3.8-27B + DSH & 4                  & 2 h 00 m 04 s      & 9.17                \\
                                          & DeepSeek + DSH    & \textbf{2}         & \textbf{50 m 39 s} & 2.73                \\
        \midrule
        \multirow{6}{*}{\texttt{2000-10}} & FunSearch         & 81                 & 6 h 48 m 40 s      & 1.68                \\
                                          & EoH               & 301                & 8 h 05 m 59 s      & 7.56                \\
                                          & ReEvo             & 40                 & 3 h 21 m 12 s      & \textbf{1.21}       \\
                                          & AgentAD           & 80                 & 45 m 55 s          & 4.31                \\
                                          & Qwen3.8-27B + DSH & \textbf{2}         & 2 h 00 m 01 s      & 8.61                \\
                                          & DeepSeek + DSH    & \textbf{2}         & \textbf{39 m 17 s} & 4.72                \\
        \bottomrule
    \end{tabular}
\end{table}

ReEvo uses the fewest tokens at every scale, averaging 0.94 million per scale, followed by FunSearch at 1.34 million. The two DSH configurations also differ in token use. DeepSeek + DSH averages 5.22 million tokens per scale, and Qwen3.8-27B + DSH averages 10.28 million.

\begin{figure}[pos=!htbp]
    \centering
    \includegraphics[width=\linewidth]{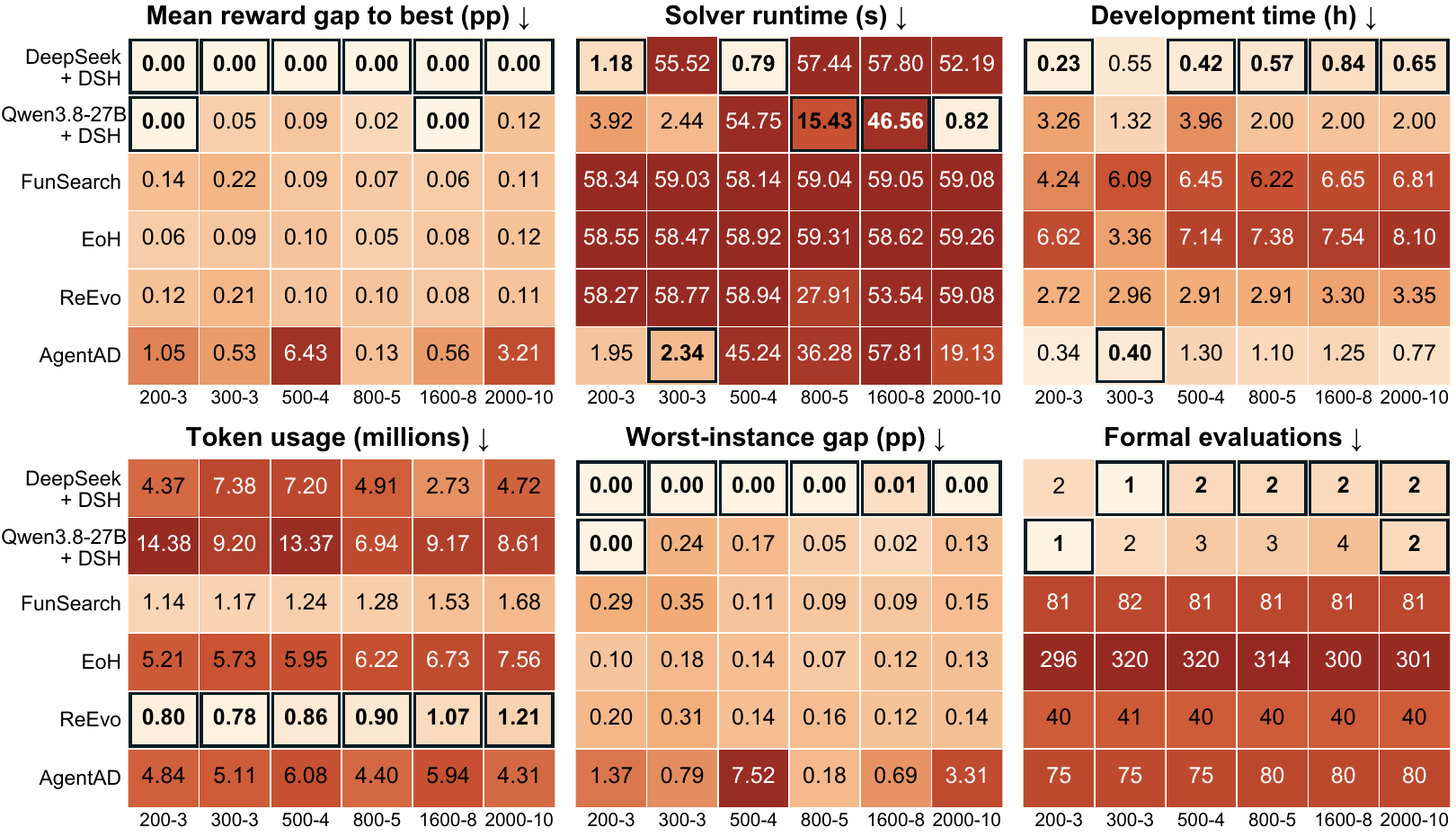}
    \caption{Per-scale performance and development cost of six LLM-based methods. Within each panel, darker orange-red shading indicates larger values. A downward arrow ($\downarrow$) indicates that smaller values are better. Outlines mark the best displayed method at each scale, including ties at table precision. The first panel subtracts each mean reward from the highest mean in Table~\ref{tab:main_results} at that scale. The worst-instance gap is the largest shortfall across five instances from the best of ten methods on each instance. Both gaps are in percentage points (pp) and use a power-law color scale (exponent 0.35) to resolve small differences. Runtime, tokens, and evaluations use logarithmic color scales.}
    \label{fig:method-metrics-by-scale}
\end{figure}

Figure~\ref{fig:method-metrics-by-scale} shows how small differences in mean reward can accompany large differences in runtime. On \texttt{2000-10}, Qwen3.8-27B + DSH takes 0.82 seconds per instance and earns 46.28\% mean reward. DeepSeek + DSH takes 52.19 seconds and earns 46.40\%, a gain of 0.12 pp. The instance-level comparison also distinguishes methods with the same mean. On \texttt{500-4}, FunSearch and Qwen3.8-27B + DSH both earn 64.37\%. However, their worst-instance shortfalls reach 0.11 and 0.17 pp, respectively. By contrast, DeepSeek + DSH maintains a 0.00 pp worst-instance gap on five scales and only 0.01 pp on \texttt{1600-8}.

\subsection{Mechanism Ablations and Solver Analysis}
\label{sec:ablations-analysis}

\paragraph{Mechanism ablations.}
Table~\ref{tab:ablations} reports three independent DeepSeek + DSH runs per ablation setting on \texttt{300-3}, evaluated on both development and 15 unseen instances. Full AgentEOS achieves 75.42 $\pm$ 0.00\% on development instances and 74.99 $\pm$ 0.01\% on unseen instances. Restricting edits to a priority function lowers unseen reward to 74.63 $\pm$ 0.03\%, a consistent drop of 0.36 pp. It also raises average formal evaluations from 2.67 to 4.67, development time from 42.60 to 62.05 minutes, and tokens from 7.56M to 9.27M.

\begin{table}[!htbp]
    \centering
    \caption{Controlled mechanism ablations on \texttt{300-3} using DeepSeek + DSH (mean $\pm$ standard deviation (SD) across three independent runs). Unseen rewards are averaged over 15 unseen instances per run.}
    \label{tab:ablations}
    \small
    \setlength{\tabcolsep}{2pt}
    \renewcommand{\arraystretch}{1.15}
    \begin{tabular*}{\linewidth}{@{}l@{\extracolsep{\fill}}ccccc@{}}
        \toprule
        \textbf{Variant}                 & \begin{tabular}[c]{@{}c@{}}\textbf{Dev $\bar{J}$}\\\textbf{(\%)}\end{tabular} & \begin{tabular}[c]{@{}c@{}}\textbf{Unseen $\bar{J}$}\\\textbf{(\%)}\end{tabular} & \textbf{Evals $K$} & \begin{tabular}[c]{@{}c@{}}\textbf{Dev time}\\\textbf{(min)}\end{tabular} & \begin{tabular}[c]{@{}c@{}}\textbf{Tokens}\\\textbf{(M)}\end{tabular} \\
        \midrule
        AgentEOS (Full)                  & \textbf{75.42 $\pm$ 0.00} & \textbf{74.99 $\pm$ 0.01}    & \textbf{2.67}      & 42.60                   & \textbf{7.56}       \\
        \addlinespace[2pt]
        \begin{tabular}[c]{@{}l@{}}$-$ Restricted to\\\phantom{$-$ }Function-Level\end{tabular} & 75.36 $\pm$ 0.05          & 74.63 $\pm$ 0.03             & 4.67               & 62.05                   & 9.27                \\
        \addlinespace[2pt]
        $-$ No Local Self-Testing        & 75.41 $\pm$ 0.01          & 74.97 $\pm$ 0.01             & 6.33               & \textbf{28.41}          & 8.64                \\
        \bottomrule
    \end{tabular*}
\end{table}

Disabling local self-testing reaches a similar unseen reward (74.97 $\pm$ 0.01\%) and finishes faster in wall-clock time (28.41 minutes). However, it more than doubles formal evaluator queries (6.33 vs.\ 2.67) and increases token usage (8.64M vs.\ 7.56M). Overall, solver-level freedom drives unseen generalization and lower cost, while local testing cuts formal evaluator queries by more than half.

\paragraph{Analysis of generated solvers.}
We inspect the development logs and final solvers of DeepSeek + DSH across all six scales. Across runs, the agent follows a clear three-step workflow. First, it analyzes the active constraints and builds a fast feasible baseline. Second, it computes relaxed upper bounds and refines the solver through local tests. Third, it submits the verified code for formal evaluation.

On \texttt{300-3}, instance analysis shows that energy (0.1 Wh/s) and storage (2.0 MB/s) scale linearly with observation duration. Each satellite's limits (100 Wh and 2000 MB) therefore reduce to 1000 s of total imaging time. The agent first writes a density-greedy baseline that runs in 0.003 s per instance and satisfies all constraints. Lagrangian and 0/1 knapsack relaxations~\parencite{knap} establish discrete-grid upper bounds averaging 1259.2 across the five instances. However, scheduling a fixed upper-bound task set directly leaves gaps when visibility windows overlap. The agent therefore pairs a 12-rule randomized greedy portfolio with simulated-annealing large neighborhood search (LNS)~\parencite{lns}. Its initial LNS prototype matches the upper bounds on three instances and falls one point short on the other two. Through local tuning, the agent divides the 55.5 s budget into six multi-start episodes. Each episode spends 60\% of its time on randomized greedy restarts and 40\% on three-operator LNS. After local tests confirm that all five instances match these discrete bounds, the agent submits once ($K = 1$). This solver earns 1259.2 mean profit ($\bar{J} = 75.42\%$) in 55.52 s per instance.

\begin{figure}[pos=!htbp]
    \centering
    \includegraphics[width=\linewidth]{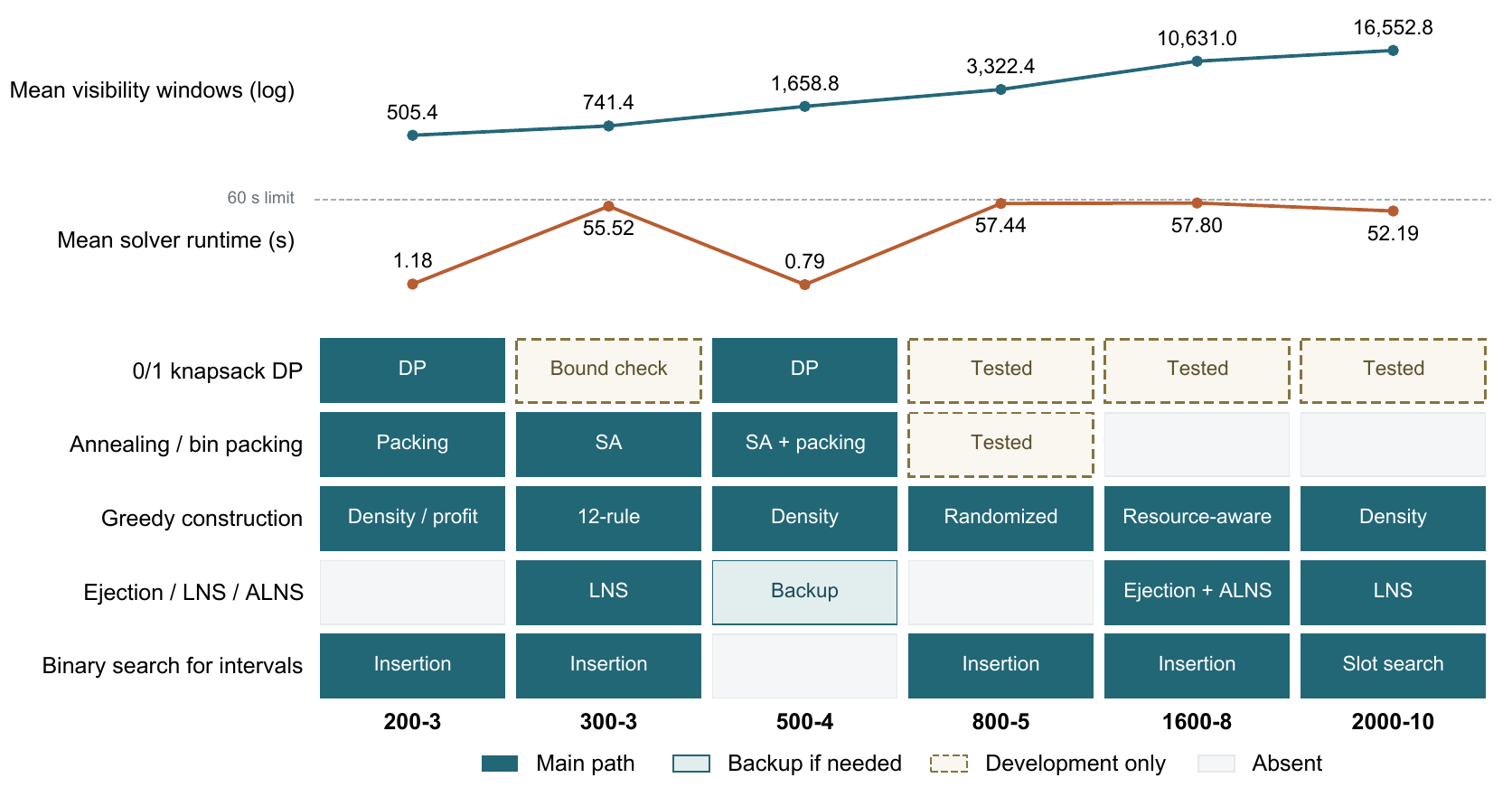}
    \caption{Structure of the final DeepSeek + DSH solvers across six scales. Dashed cells describe development experiments. On \texttt{300-3}, knapsack DP supplied a reward bound. On \texttt{500-4}, the solver retains neighborhood search as a backup if packing falls short and time remains. SA denotes simulated annealing. The upper plots show mean visibility-window count (log scale) and mean time to return a schedule.}
    \label{fig:solver-structure}
\end{figure}

Figure~\ref{fig:solver-structure} summarizes the designs selected through local tests at each scale. On \texttt{200-3}, knapsack DP selects tasks for packing and interval scheduling, taking 1.18~s per instance. On \texttt{500-4}, the agent compares greedy construction with ruin-and-recreate search before adopting a three-stage decomposition. This pipeline combines 0/1 knapsack DP, simulated-annealing bin packing~\parencite{anneal}, and continuous interval scheduling. During testing, comparing tracked and recomputed satellite loads reveals a bug in the pairwise swap update. Fixing this bug lets the solver match the discrete-grid upper bound on all five \texttt{500-4} instances. Continuous resource relaxations give slightly higher bounds (1261.6 on \texttt{300-3} and 1807.4 on \texttt{500-4}), and confirm optimality on one \texttt{200-3} instance. This solver achieves 1804.2 mean profit ($\bar{J} = 64.46\%$) in 0.79 s per instance. On \texttt{800-5}, the agent evaluates knapsack DP, bin packing, perturbed DP targets, and task swaps. On all five instances, the tested packing routine fails to assign the full knapsack target. The submitted solver uses randomized density-greedy restarts. This solver reaches 2354.4 mean profit ($\bar{J} = 54.11\%$) in 57.44 s across the five instances.

At larger scales with over ten thousand windows, the agent favors fast neighborhood updates under the 60 s limit. On \texttt{1600-8}, it tests knapsack targets, ejection local search, multi-start search, and ruin-and-recreate loops. It keeps a resource-aware greedy constructor paired with ejection local search and randomized ALNS. This design earns 4058.8 mean profit ($\bar{J} = 46.71\%$) in 57.80 s per instance. On \texttt{2000-10}, the agent speeds up interval insertion with binary search and compares DP-guided assignment against multi-operator LNS. It retains the density-greedy and LNS solver, reaching 5111.2 mean profit ($\bar{J} = 46.40\%$) in 52.19 s. Across all six scales, local testing helps the agent test decompositions, fix bugs, and tune runtimes before submission.

\subsection{Generalization, Transfer, and Constraint Robustness}
\label{sec:generalization-robustness}

\paragraph{Generalization to unseen instances.}
We test all ten frozen solvers on 15 unseen instances at each scale without further LLM calls. Table~\ref{tab:unseen-results} reports the mean normalized reward and mean runtime across these 90 new instances. Every method produces feasible schedules across all 900 runs. DeepSeek + DSH achieves the highest mean reward on all six scales, tying for first on \texttt{1600-8}. Its reward ranges from 92.67\% on \texttt{200-3} to 46.44\% on \texttt{2000-10}. It runs in under one second on \texttt{200-3} (0.68 s) and \texttt{500-4} (0.75 s). On the other four scales, its mean runtime stays between 52.97 s and 58.56 s.

\begin{table}[!htbp]
    \centering
    \caption{Same-scale performance on 15 unseen instances per scale. $\bar{J}$ is mean normalized reward in percent; $\bar{\ell}$ is mean runtime in seconds.}
    \label{tab:unseen-results}
    \small
    \setlength{\tabcolsep}{2.5pt}
    \renewcommand{\arraystretch}{1.15}
    \begin{tabular}{@{}l*{12}{r}@{}}
        \toprule
        \multirow{2}{*}{\textbf{Method}} & \multicolumn{2}{c}{\texttt{200-3}} & \multicolumn{2}{c}{\texttt{300-3}} & \multicolumn{2}{c}{\texttt{500-4}} & \multicolumn{2}{c}{\texttt{800-5}} & \multicolumn{2}{c}{\texttt{1600-8}} & \multicolumn{2}{c}{\texttt{2000-10}}                                                                                                             \\
        \cmidrule(lr){2-3}\cmidrule(lr){4-5}\cmidrule(lr){6-7}\cmidrule(lr){8-9}\cmidrule(lr){10-11}\cmidrule(lr){12-13}
                                         & $\bar{J}$ (\%)                     & $\bar{\ell}$ (s)                   & $\bar{J}$ (\%)                     & $\bar{\ell}$ (s)                   & $\bar{J}$ (\%)                      & $\bar{\ell}$ (s)                     & $\bar{J}$ (\%) & $\bar{\ell}$ (s) & $\bar{J}$ (\%) & $\bar{\ell}$ (s) & $\bar{J}$ (\%) & $\bar{\ell}$ (s) \\
        \midrule
        Greedy                           & 91.53                              & \textbf{0.09}                      & 72.92                              & \textbf{0.21}                      & 61.65                               & \textbf{0.65}                        & 51.07          & \textbf{1.67}    & 42.02          & \textbf{9.08}    & 42.11          & 15.63            \\
        GA                               & 92.00                              & 11.97                              & 73.92                              & 21.37                              & 62.44                               & 59.13                                & 51.07          & 60.00            & 42.02          & 60.01            & 42.11          & 60.02            \\
        ALNS                             & 92.08                              & 60.00                              & 73.40                              & 60.00                              & 62.10                               & 60.01                                & 51.36          & 60.01            & 42.40          & 60.01            & 42.48          & 60.01            \\
        PPO                              & 91.40                              & 2.02                               & 72.85                              & 1.93                               & 61.62                               & 2.22                                 & 50.88          & 5.68             & 41.70          & 24.91            & 41.80          & 43.10            \\
        \midrule
        FunSearch                        & 92.45                              & 58.20                              & 74.83                              & 58.92                              & 64.46                               & 58.09                                & 54.66          & 59.03            & 46.29          & 58.73            & 46.36          & 59.07            \\
        EoH                              & 92.62                              & 58.52                              & 74.91                              & 58.21                              & 64.45                               & 58.71                                & 54.70          & 59.25            & 46.25          & 58.57            & 46.32          & 59.06            \\
        ReEvo                            & 92.41                              & 54.14                              & 74.83                              & 58.79                              & 64.40                               & 58.73                                & 54.61          & 19.62            & 46.24          & 31.21            & 46.32          & 59.08            \\
        AgentAD                          & 91.38                              & 0.85                               & 74.50                              & 1.64                               & 60.40                               & 45.28                                & 54.61          & 23.75            & 45.80          & 37.16            & 43.20          & 20.12            \\
        \midrule
        \begin{tabular}[c]{@{}l@{}}Qwen3.8-27B\\+ DSH\end{tabular}   & 92.60                              & 10.34                              & 69.91                              & 4.04                               & 64.45                               & 55.03                                & 54.74          & 40.97            & \textbf{46.35} & 42.71            & 46.43          & \textbf{4.99}    \\
        \addlinespace[2pt]
        \begin{tabular}[c]{@{}l@{}}DeepSeek\\+ DSH\end{tabular}   & \textbf{92.67}                     & 0.68                               & \textbf{74.99}                     & 55.64                              & \textbf{64.56}                      & 0.75                                 & \textbf{54.76} & 58.03            & \textbf{46.35} & 58.56            & \textbf{46.44} & 52.97            \\
        \bottomrule
    \end{tabular}
\end{table}

Qwen3.8-27B + DSH matches or closely trails DeepSeek + DSH on five of the six scales. It ties for first on \texttt{1600-8} (46.35\%) and finishes \texttt{2000-10} in 4.99 s with 46.43\% reward. On \texttt{300-3}, however, one run returns a valid empty schedule, lowering its mean reward to 69.91\%. Across the other 14 instances, its average stays near 74.90\%, showing an isolated failure. FunSearch, EoH, and ReEvo generalize steadily, staying within 0.05 to 0.26 pp of DeepSeek + DSH. FunSearch and EoH spend 58--59 s per instance at every scale. ReEvo is faster on \texttt{800-5} (19.62 s) and \texttt{1600-8} (31.21 s). AgentAD is fast on small scales (0.85--1.64 s) but drops sharply on \texttt{500-4} (60.40\%) and \texttt{2000-10} (43.20\%).

Traditional OR and DRL baselines trail the top LLM-based solvers across all scales. The gap to the best OR baseline widens from 0.59 points on \texttt{200-3} to nearly four points on \texttt{1600-8} and \texttt{2000-10}. Greedy stays fastest on five scales (0.09--9.08 s). By contrast, ALNS reaches 60 s on all six scales, while GA approaches or hits 60 s from \texttt{500-4} onward. PPO runs faster than GA and ALNS but scores slightly below Greedy at every scale. Overall, the top agent-built solvers preserve their reward advantage on unseen instances.

\paragraph{Cross-scale transfer without further development.}
We next take the six LLM-developed solvers from \texttt{500-4} and apply them directly to larger scales. Each frozen solver runs on the 15 unseen instances of \texttt{800-5}, \texttt{1600-8}, and \texttt{2000-10} without LLM calls. Table~\ref{tab:transfer-500} compares each transferred solver against its native counterpart developed at the target scale. Under the strict 60 s rule, timed-out runs score zero. We also retry timed-out runs with relaxed cutoffs as a diagnostic check. Across all 270 initial runs, 28 (10.37\%) time out. Both DeepSeek + DSH and Qwen3.8-27B + DSH finish all 45 transfer runs within 60 s. DeepSeek + DSH achieves the highest transfer reward on all three target scales. Relative to native development, its reward changes by $+0.03$, $-0.02$, and $-0.05$ pp. It is also faster than its native solver at every target scale, running in 5.54 s, 38.89 s, and 50.25 s. Qwen3.8-27B + DSH also transfers cleanly, losing 0.03 to 0.08 pp while running in about 55 s.

\begin{table}[!htbp]
    \centering
    \caption{Direct transfer from \texttt{500-4}. Strict $\bar{J}$ scores timeouts (TO) as zero (timeout count in parentheses). Diagnostic (Diag.) $\bar{J}$ and $\bar{\ell}$ include relaxed-cutoff retries; $\Delta = \bar{J}_{\mathrm{diag}} - \bar{J}_{\mathrm{native}}$ in percentage points (pp).}
    \label{tab:transfer-500}
    \small
    \setlength{\tabcolsep}{3pt}
    \renewcommand{\arraystretch}{1.12}
    \begin{tabular*}{\linewidth}{@{}l@{\extracolsep{\fill}}lrrrrrr@{}}
        \toprule
        \multirow{2}{*}[-\dimexpr(\aboverulesep+\belowrulesep+\cmidrulewidth)/2\relax]{\textbf{Target}} & \multirow{2}{*}[-\dimexpr(\aboverulesep+\belowrulesep+\cmidrulewidth)/2\relax]{\textbf{Method}} & \multicolumn{3}{c}{\textbf{Mean reward (\%)}} & & \multicolumn{2}{c}{\textbf{Runtime (s)}} \\
        \cmidrule(lr){3-5}\cmidrule(l){7-8}
        & & \textbf{Native} & \textbf{Strict (TO)} & \textbf{Diag.} & \textbf{$\Delta$ (pp)} & \textbf{Native} & \textbf{Diag.} \\
        \midrule
        \multirow{6}{*}{\texttt{800-5}}
        & FunSearch         & 54.66                      & 54.67 (0)          & 54.67          & +0.01            & 59.03          & 58.54          \\
        & EoH               & 54.70                      & 51.00 (1)          & 54.64          & $-$0.07          & 59.25          & 59.20          \\
        & ReEvo             & 54.61                      & 47.35 (2)          & 54.65          & \textbf{+0.03}   & \textbf{19.62} & 59.88          \\
        & AgentAD           & 54.61                      & 29.04 (0)          & 29.04          & $-$25.57         & 23.75          & 45.59          \\
        & Qwen3.8-27B + DSH & 54.74                      & 54.71 (0)          & 54.71          & $-$0.03          & 40.97          & 55.04          \\
        & DeepSeek + DSH    & \textbf{54.76}             & \textbf{54.79 (0)} & \textbf{54.79} & +0.03            & 58.03          & \textbf{5.54}  \\
        \midrule
        \multirow{6}{*}{\texttt{1600-8}}
        & FunSearch         & 46.29                      & 40.07 (2)          & 46.23          & $-$0.06          & 58.73          & 59.62          \\
        & EoH               & 46.25                      & 21.55 (8)          & 46.22          & $-$0.03          & 58.57          & 61.21          \\
        & ReEvo             & 46.24                      & 43.33 (0)          & 43.33          & $-$2.91          & \textbf{31.21} & 58.56          \\
        & AgentAD           & 45.80                      & 6.73 (0)           & 6.73           & $-$39.08         & 37.16          & 46.21          \\
        & Qwen3.8-27B + DSH & 46.35                      & 46.29 (0)          & 46.29          & $-$0.06          & 42.71          & 55.33          \\
        & DeepSeek + DSH    & \textbf{46.35}             & \textbf{46.33 (0)} & \textbf{46.33} & \textbf{$-$0.02} & 58.56          & \textbf{38.89} \\
        \midrule
        \multirow{6}{*}{\texttt{2000-10}}
        & FunSearch         & 46.36                      & 46.32 (0)          & 46.32          & \textbf{$-$0.04} & 59.07          & 59.06          \\
        & EoH               & 46.32                      & 3.09 (14)          & 44.19          & $-$2.13          & 59.06          & 70.22          \\
        & ReEvo             & 46.32                      & 43.50 (0)          & 43.50          & $-$2.82          & 59.08          & 58.57          \\
        & AgentAD           & 43.20                      & 2.50 (1)           & 2.86           & $-$40.34         & 20.12          & 47.18          \\
        & Qwen3.8-27B + DSH & 46.43                      & 46.35 (0)          & 46.35          & $-$0.08          & \textbf{4.99}  & 55.05          \\
        & DeepSeek + DSH    & \textbf{46.44}             & \textbf{46.39 (0)} & \textbf{46.39} & $-$0.05          & 52.97          & \textbf{50.25} \\
        \bottomrule
    \end{tabular*}
\end{table}

\begin{figure}[pos=!htbp]
    \centering
    \includegraphics[width=\linewidth]{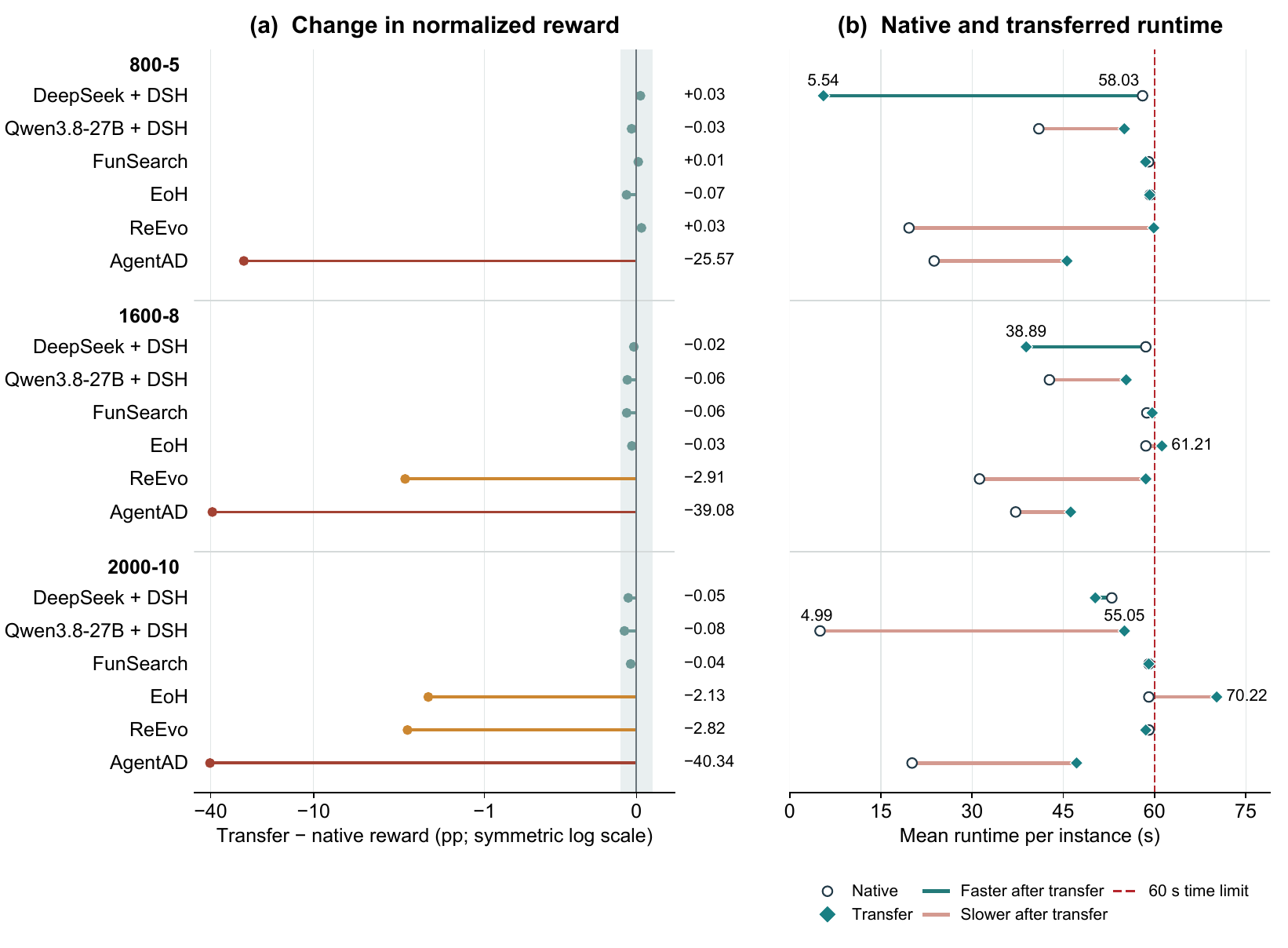}
    \caption{Direct transfer from \texttt{500-4} to three larger scales. (a) Diagnostic transferred minus native mean reward, in percentage points (pp), on a symmetric log axis. The shaded band spans $\pm0.1$ pp. (b) Mean runtimes on the same 15 target instances. The dashed line marks the original 60~s limit. Transfer means include the retained timeout retries.}
    \label{fig:transfer-comparison}
\end{figure}

Figure~\ref{fig:transfer-comparison} pairs the reward changes in Table~\ref{tab:transfer-500} with their runtime differences. Evolutionary baselines show sharp drops under the strict 60 s cutoff. FunSearch times out twice on \texttt{1600-8}, lowering its strict mean to 40.07\%, while diagnostic retries recover 46.23\%. EoH times out on 1, 8, and 14 instances across the three scales, reducing its strict \texttt{2000-10} mean to 3.09\%. Relaxing the cutoff recovers 44.19\% on \texttt{2000-10}, though mean runtime reaches 70.22 s. ReEvo times out twice on \texttt{800-5} (47.35\% strict) and loses nearly three points on larger scales without timeouts. By contrast, AgentAD finishes every \texttt{1600-8} run on time yet scores only 6.73\%, and drops to 2.50\% strictly on \texttt{2000-10}. Comparing strict and diagnostic scores separates timeout sensitivity (EoH) from solver degradation (AgentAD).

Overall, DeepSeek + DSH, Qwen3.8-27B + DSH, and FunSearch transfer across scales with minimal reward loss. In contrast, ReEvo, EoH, and AgentAD suffer clear quality drops or runtime overruns as problem size grows.

\paragraph{Robustness to decoupled resource constraints.}
On \texttt{300-3}, energy and storage limits both reduce to 1000 s of imaging time. To test robustness when these resources decouple, we rescale task demands while keeping rewards, windows, and capacities fixed. Half of the tasks scale energy by $1.5\times$ and data by $0.5\times$; the other half reverse these factors. We run the frozen \texttt{300-3} solvers from DeepSeek + DSH, EoH, and Qwen3.8-27B + DSH without retraining. Table~\ref{tab:rule-robustness} shows that all 120 runs return feasible schedules within 60 s.

\begin{table}[!htbp]
    \centering
    \caption{Frozen \texttt{300-3} solvers under decoupled energy and storage demands. All 120 runs are feasible within 60 s. Changes are in percentage points (pp).}
    \label{tab:rule-robustness}
    \small
    \setlength{\tabcolsep}{5pt}
    \renewcommand{\arraystretch}{1.15}
    \begin{tabular}{@{}llrrr@{}}
        \toprule
        \textbf{Instance Set}        & \textbf{Method}   & \textbf{Original $\bar{J}$ (\%)} & \textbf{Decoupled $\bar{J}$ (\%)} & \textbf{Change (pp)} \\
        \midrule
        \multirow{3}{*}{Dev (5)}     & DeepSeek + DSH    & 75.42                            & \textbf{75.29}                    & $-$0.13              \\
                                     & EoH               & 75.33                            & 74.99                             & $-$0.35              \\
                                     & Qwen3.8-27B + DSH & 75.37                            & 70.58                             & $-$4.79              \\
        \midrule
        \multirow{3}{*}{Unseen (15)} & DeepSeek + DSH    & 74.99                            & \textbf{74.90}                    & $-$0.09              \\
                                     & EoH               & 74.91                            & 74.60                             & $-$0.31              \\
                                     & Qwen3.8-27B + DSH & 69.91                            & 66.60                             & $-$3.31              \\
        \bottomrule
    \end{tabular}
\end{table}

On the 15 unseen instances, DeepSeek + DSH drops by only 0.09 pp. EoH drops by 0.31 points, while Qwen3.8-27B + DSH falls by 3.31 points. Code inspection explains this gap. DeepSeek + DSH reads per-task energy and data values and checks both limits during construction and search. In contrast, Qwen3.8-27B + DSH converts both limits into one duration cap and hardcodes 1000 s in its repair routine. Under heterogeneous demands, that duration proxy selects infeasible observations that the evaluator rejects. Explicitly tracking both resources makes the frozen DeepSeek + DSH solver robust to decoupled rules.

\section{Discussion}
\label{sec:discussion}

\subsection{Search freedom and development cost}

Giving LLM agents full control over solver design improves both schedule quality and development efficiency. In the 300-3 ablation, restricting edits to a priority function reduced unseen reward by 0.36 pp. That restriction also increased formal evaluations, development time, and token usage. With a fixed template, the LLM can only tune local priority rules to work around structural bottlenecks. With solver-level freedom, the agent can choose decompositions, data structures, and search strategies directly.

Local self-testing plays a separate role by moving debugging out of the formal evaluator. Removing local tests reached similar unseen reward faster, but more than doubled formal evaluations (6.33 versus 2.67). Keeping formal evaluations low is practical when full orbital validation is costly or slow.

Token cost shows the opposite trade-off. DeepSeek + DSH cut formal evaluations over tenfold and averaged 0.54 hours per scale. Still, it used 5.22 million tokens per scale, versus 0.94 million for ReEvo and 1.34 million for FunSearch. Qwen3.8-27B + DSH used even more tokens, averaging 10.28 million per scale. Multi-round local testing and debugging build longer contexts than single-turn rule generation. Open-workspace agents therefore trade higher token usage for shorter wall-clock development and far fewer formal evaluations.

\subsection{Scale adaptation and runtime-quality trade-offs}

Code inspection shows why agent-built solvers outperform traditional heuristics and evolutionary baselines across scales. Instead of reusing one template, DeepSeek + DSH adapted its solver structure to problem size. On 200-3 and 500-4, it paired knapsack DP with packing to finish in about one second. On 500-4, this solver beat 60-second CP-SAT in mean profit while running 69 times faster. Once visibility windows passed ten thousand, exact packing no longer fit the 60-second limit. On 1600-8 and 2000-10, the agent switched to greedy construction, binary-search interval insertion, and neighborhood search. By contrast, ALNS hit the 60-second limit on all six scales, and GA reached 60 seconds from 500-4 onward; both matched Greedy on 2000-10 development instances.

The results also highlight sharp trade-offs between reward and runtime. On 2000-10 development instances, DeepSeek + DSH beat Qwen3.8-27B + DSH by only 0.12 pp. However, DeepSeek + DSH needed 52.19 seconds per instance, while Qwen3.8-27B + DSH took 0.82 seconds. On unseen 2000-10 instances, the reward gap narrowed to 0.01 pp with a tenfold runtime gap. In time-critical operations, a much faster solver can be more useful than a tiny reward gain. Benchmarks should therefore track runtime alongside reward rather than ranking methods on reward alone.

\subsection{Generalization, transfer, and failure modes}

A key risk in automated solver design is overfitting to a small development set. Across 90 unseen instances, DeepSeek + DSH kept the highest mean reward on all six scales with full feasibility. Its frozen 500-4 solver also transferred to 800-5, 1600-8, and 2000-10 with zero timeouts and tiny reward changes. Transferred evolutionary baselines failed in two different ways. EoH timed out on 23 of 45 transfer runs, though relaxed cutoffs recovered most of its reward. AgentAD finished on time on 1600-8 but lost 39.08 pp, showing solver degradation rather than timeout sensitivity. Reporting both strict and diagnostic scores separates runtime overruns from poor algorithmic scaling.

Closer inspection also exposed reliability risks in agent-written code. On 300-3 unseen instances, Qwen3.8-27B + DSH returned a valid empty schedule once, pulling its mean down to 69.91\%. When energy and storage decoupled on 300-3, Qwen3.8-27B + DSH also lost 3.31 pp on unseen instances. Its repair routine converted both limits into one hardcoded 1000-second imaging cap. DeepSeek + DSH read and checked per-task energy and storage separately, losing only 0.09 pp. This gap shows that agents can exploit coincidental structure in development instances as fragile shortcuts. Decoupled constraint tests are therefore necessary to catch hidden hardcoding before deployment.

\section{Conclusion}
\label{sec:conclusion}
We presented AgentEOS-Bench to evaluate LLM agents on multi-satellite Earth observation scheduling. It combines configurable instances, dual search modes, and detailed feedback to compare traditional, evolutionary, and agentic methods. Across six scales, DeepSeek + DSH builds scale-adaptive solvers from scratch in 0.54 hours per scale on average. It achieves the highest mean reward on development and unseen instances and outperforms 60 s CP-SAT on medium scales. Its frozen solvers transfer to larger scales without timeouts and stay robust when energy and storage decouple. Ablations show that solver-level freedom helps generalization, while local testing cuts formal evaluations by over half. Overall, open-workspace agents trade higher token use for faster development and far fewer evaluations. Future work will test rule redesign, multi-run stability, and online rescheduling under cloud uncertainty.

\section*{Funding}
This work was supported by the Shenzhen Science and Technology Program (Grant No. KJZD20240903103701003).
\printbibliography
\end{document}